\documentclass[10pt,twocolumn,letterpaper]{article}

\usepackage[pagenumbers]{cvpr}      %

\usepackage{makecell}
\usepackage{colortbl}
\newcolumntype{R}{>{\columncolor{white}[0pt][0pt]}r}
\newcolumntype{C}{>{\columncolor{white}[0pt][0pt]}c}
\definecolor{RankFirst}{HTML}{FFE2BD}
\definecolor{RankSecond}{HTML}{DDEDFC}
\definecolor{RankThird}{HTML}{E3F3E8}
\DeclareRobustCommand{\ranklegend}{\colorbox{RankFirst}{1st}\,\colorbox{RankSecond}{2nd}\,\colorbox{RankThird}{3rd}}

\usepackage{microtype}

\makeatletter
\renewcommand\paragraph{\@startsection{paragraph}{4}{\z@}%
  {6pt plus 1pt minus 1pt}{-1em}{\normalfont\normalsize\bfseries}}
\newcommand{\mainpaperspacing}{%
  \captionsetup[figure]{skip=6pt}%
  \setlength{\textfloatsep}{20pt plus 2pt minus 2pt}%
  \setlength{\dbltextfloatsep}{20pt plus 2pt minus 2pt}%
  \setlength{\floatsep}{12pt plus 2pt minus 2pt}%
  \setlength{\dblfloatsep}{12pt plus 2pt minus 2pt}%
  \setlength{\intextsep}{12pt plus 2pt minus 2pt}%
  \renewcommand\paragraph{\@startsection{paragraph}{4}{\z@}%
    {10pt plus 1pt minus 1pt}{-1em}{\normalfont\normalsize\bfseries}}%
}
\makeatother

\usepackage{longtable}

\definecolor{cvprblue}{rgb}{0.21,0.49,0.74}
\usepackage[pagebackref,breaklinks,colorlinks,allcolors=cvprblue]{hyperref}

\title{What Memory Do World Models Need?}

\author{
Mingxuan Cui \quad Shihua Zhang \quad Haiquan Lu \quad Xinchao Wang\\
National University of Singapore\\
{\small\ttfamily mingxuancui@u.nus.edu \quad suhzhang001@gmail.com \quad
haiquanlu@u.nus.edu \quad xinchao@nus.edu.sg}
}

\hypersetup{pdftitle={What Memory Do World Models Need?},pdfauthor={Mingxuan Cui, Shihua Zhang, Haiquan Lu, Xinchao Wang}}

\begin{document}
\maketitle
\begingroup
\mainpaperspacing
\begin{abstract}
Interactive video world models must preserve a scene's appearance and spatial layout on revisits. 
This requires earlier visual information, but retaining the growing history as memory is increasingly costly.
To reduce this cost, learned memory compression condenses long-range context into compact states but can lose fine detail and spatial consistency. Training-free history selection retains detailed observations, yet may discard information needed on a later revisit.
These strategies offer complementary strengths: long-term summarization and detailed observation, respectively.
However, combining them uniformly increases computational cost and can create competition for attention between overlapping representations of the same history.
We therefore propose \textbf{AptMem}, an \textbf{A}da\textbf{pt}ive \textbf{Mem}ory scheme that tailors each attention head's history using long-range summaries, visual detail, or both.
In AptMem, the Summary Codec learns a compact key--value (KV) summary of long-range context, while the Exemplar Selector retains representative original KV entries for visual detail.
At each attention computation, each head reads its assigned memory form---exemplars, summaries, or both---allowing different heads to draw on these complementary forms of history selectively.
To select the memory structure for each attention head, we also propose Response-based Head Allocation alongside Summary Codec training. %
For each head, we measure how exemplar-only, summary-only, and joint memory change its attention response relative to full history. These response errors and each memory form's KV storage guide candidate assignments, which we evaluate using whole-model response error and video quality while keeping the backbone frozen.
On WBench, AptMem achieves higher aggregate quality than the evaluated memory-reduction baselines and comparable quality to full-history KV. Separate profiling shows lower latency and peak GPU memory than full-history KV.
\end{abstract}

\begin{figure}[t]
\centering
\captionsetup{skip=2pt}
\includegraphics[width=\linewidth,trim=12bp 1bp 4bp 4bp,clip]{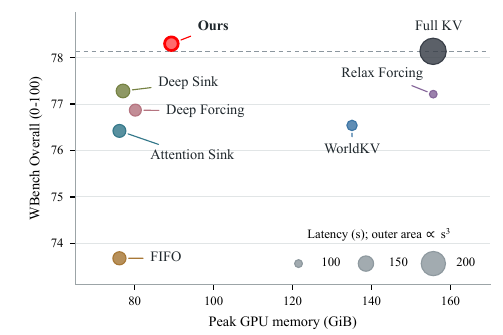}
\caption{Quality and cost. Navigation158 Overall versus peak GPU memory in separate 381-frame B200 profiles. Bubble outer area encodes cubed latency; dashed line: Full KV.}
\label{fig:efficiency}
\end{figure}

\section{Introduction}
\label{sec:intro}

\begin{figure*}[t]
\centering
\includegraphics[width=\textwidth]{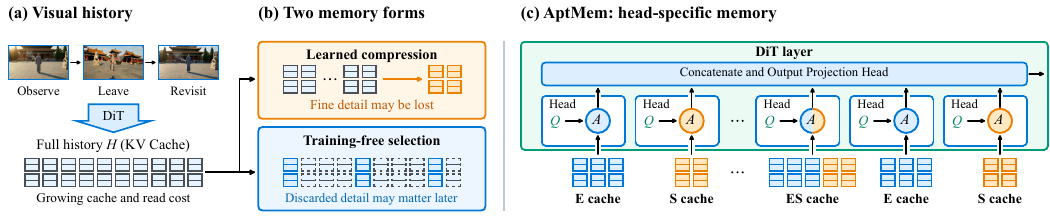}
\caption{(a) DiT builds a growing KV history of generated views. (b) Complementary gaps of compression and selection. (c) AptMem supplies each head with exemplar (E), summary (S), or joint (ES) KV caches, selected by calibration response fidelity under a storage budget. Dark gray: original KV; blue: selected exemplars; gray dashed: unselected KV; orange: learned KV; $Q$: current queries; $A$: attention. Counts are schematic.}
\label{fig:motivation}
\end{figure*}

Interactive video world models must remember the worlds they generate. When the camera revisits a room, recovering its objects, textures, and spatial layout requires visual information from earlier observations \cite{xiao2025worldmem,wu2025spatialmemory}. We study this requirement in autoregressive video world models that retain such information in a key--value (KV) cache \cite{huang2025selfforcing,gao2026lingbotworld2}. These models condition each new video chunk on the cached history through attention. Retaining all historical KV makes storage and attention costs grow as generation proceeds \cite{yesiltepe2026videomla} (Fig.~\ref{fig:motivation}(a)). Reducing the cache can lower these costs, but also remove visual evidence needed for later revisits \cite{yi2026worldkv}.

One approach to reducing the cost of history is learned memory compression, which condenses earlier observations into compact states that are updated over time \cite{yu2025videossm}. Such states extend temporal coverage, but may lose the spatial correlations needed to recover earlier views \cite{po2025ssmworld}.

Another approach is training-free history selection, which retains a subset of original KV entries without learned compression \cite{zhao2026relaxforcing,yi2026worldkv}. Selection can use attention from current and recent frames to identify useful entries \cite{yi2025deepforcing}, but current usefulness does not establish what a future view will need \cite{peng2026car}. A detail may therefore be discarded while the camera faces elsewhere, before becoming useful on a later revisit.

These limitations raise the question: \emph{what memory do world models need?} The two approaches point to complementary needs (Fig.~\ref{fig:motivation}(b)): long-term summarization of a broader span of observations and detailed observation that preserves original visual evidence. Using both can address these needs, but supplying both representations throughout the model adds storage and computation. Their overlapping representations of the same history can also compete for attention. We therefore ask: \emph{how should long-term summarization and detailed observation be combined?}

Inspired by prior work showing that attention heads in autoregressive video diffusion differ in their reliance on recent and distant context \cite{guo2026dummyforcing,ji2026forcingkv}, we examine how the two forms of memory contribute at the head level. Our ablations show that combining original entries and summaries at every head improves consistency over either representation alone, while selecting their placement across heads improves it further (Table~\ref{tab:ablation}). Motivated by these findings, we compare how the two forms of memory affect each head's attention output and select which representation it receives (Fig.~\ref{fig:motivation}(c)).

We therefore propose \textbf{AptMem}, an adaptive scheme that selects which historical representation each attention head reads (Fig.~\ref{fig:method}). An \emph{Exemplar Selector} retains representative original KV entries as exemplars, providing visual detail. A \emph{Summary Codec} learns compact KV summaries of broader historical context. Together, they provide the detail and summary that AptMem allocates across heads. At each attention computation, a head reads exemplars (E), summaries (S), or both (ES), alongside recent observations kept uncompressed for immediate temporal context. Training uses full-history attention outputs and final model predictions as supervision, preparing the summaries for use with or without exemplars.

Alongside Summary Codec training, we propose \emph{Response-based Head Allocation} to select one of these three memory structures for each head. On sample histories used for calibration, we compare each head's attention output under each structure with its output using full history; these deviations define its response errors. Together with the storage required by each structure, these errors guide candidate assignments of E, S, and ES across heads. We screen these assignments using the model's final-prediction error against full history and the quality of generated videos. The backbone remains frozen throughout, and the chosen assignment remains fixed during generation.

On WBench's 158 navigation cases with the 14B LingBot-World v2 backbone \cite{gao2026lingbotworld2,ying2026wbench}, our method achieves an Overall score of 78.30, compared with 78.13 for full-history KV, with gains in four of the five evaluation dimensions (Table~\ref{tab:main}). We also profile the cost of generating a 381-frame video (Fig.~\ref{fig:efficiency}): our implementation runs $1.41\times$ as fast as full-history KV with 42.6\% lower peak GPU memory, under identical runtime settings (Sec.~\ref{sec:efficiency}).

Our contributions are:

\begin{itemize}
\item
  We study memory design in autoregressive video world models at the level of individual attention heads, with selective access to detailed original evidence, compressed temporal context, or both.
\item
  We introduce AptMem and Response-based Head Allocation for a frozen backbone. Learned summaries and original exemplars provide complementary history; calibration selects their use per head through response error, retained-KV storage, and video evaluation.
\item
  On WBench, our allocation maintains full-history-level aggregate performance, with gains in four of five evaluation dimensions. Separate profiling shows lower latency and peak memory under the same attention backend.
\end{itemize}

\section{Related Work}
\label{sec:related}

\subsection{Memory for video world models}

Learned memory compresses past observations through recurrent states \cite{po2025ssmworld,yu2025videossm}, token packing \cite{zhang2025framepack}, or low-rank KV latents \cite{yesiltepe2026videomla}. RELIC uses camera-conditioned history encoding \cite{hong2025relic}, DecMem combines global retrieval with local memory \cite{yang2026decmem}, and CaR retrieves from compressed context using viewpoint-aware attention \cite{peng2026car}. These approaches broaden temporal coverage while limiting the stored representation.

Retrieval and selection preserve original evidence. WorldMem retrieves frames and states \cite{xiao2025worldmem}; spatial memory pairs a global point map with reference frames \cite{wu2025spatialmemory}; WorldKV retrieves and deduplicates archived KV \cite{yi2026worldkv}. Deep Forcing selects history using recent attention \cite{yi2025deepforcing}, while Relax Forcing considers initial-scene references and recent-context redundancy \cite{zhao2026relaxforcing}. Context Forcing retains recent and selected older context \cite{chen2026contextforcing}, and WorldTrace remaps old history to positions within the model's trained range \cite{wu2026worldtrace}. AptMem combines detail retained in original exemplars with learned summaries and selects their use per head.

\subsection{Selective and recurrent memory}

Language-model caches retain recent context alongside high-attention tokens in H$_2$O or initial tokens in StreamingLLM \cite{zhang2023h2o,xiao2024efficient}. Compressive Transformers and Infini-attention maintain compressed recurrent states \cite{rae2020compressive,munkhdalai2024infiniattention}, while LESS combines learned memory with sparse original KV \cite{dong2024less}. Video diffusion additionally requires history to serve repeated denoising queries and spatially consistent later views \cite{huang2025selfforcing,yi2026worldkv}. AptMem evaluates memory choices across denoising states and trains summaries for use with or without original exemplars.

\subsection{Layer- and head-dependent allocation}

In language models, PyramidKV and SqueezeAttention vary cache budgets across layers \cite{cai2024pyramidkv,wang2025squeezeattention}; Ada-KV allocates budgets across heads \cite{feng2025adakv}. DuoAttention gives full history to retrieval heads and short caches to streaming heads \cite{xiao2025duoattention}. In video diffusion, Dummy Forcing assigns history access by head \cite{guo2026dummyforcing}, Forcing-KV uses head-specific pruning \cite{ji2026forcingkv}, and ISPA combines layer-specific history access with instance-level weight adaptation \cite{fu2026ispa}. AptMem selects each head's representation from exemplars, summaries, or both. Response error against full history and KV storage guide candidates for whole-model screening and video evaluation; the chosen assignment and backbone remain fixed during generation.

\section{Method}
\label{sec:method}

AptMem supplies each attention head with original exemplars, learned summaries, or both (Fig.~\ref{fig:method}). Its Exemplar Selector retains visual detail in original KV entries, while its Summary Codec learns compact summaries of broader historical context. Training matches full-history outputs; calibration uses response error, retained-KV storage, and video evaluation to select each head's memory structure. We first define these representations and their readout, then explain how training and allocation prepare them for generation.

\begin{figure*}[t]
\centering
\includegraphics[width=\textwidth]{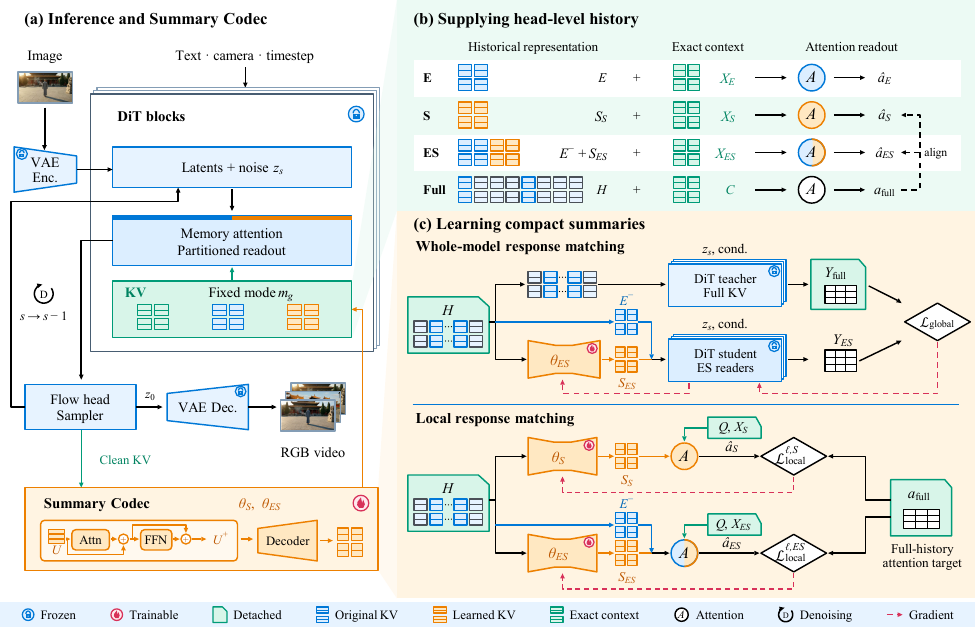}
\caption{AptMem combines summary and detail. (a) Generation and summary updates. (b) Per-head historical representations and uncompressed context. (c) Summary training matches full-history head and model outputs. Both objectives train the joint codec $\theta_{ES}$; head-level matching also trains the standalone codec $\theta_S$. Blue cells: original exemplars; green tags: features held constant during training; red dashed arrows: gradient paths. DiT weights remain frozen.}
\label{fig:method}
\end{figure*}

\subsection{Memory in a frozen world model}
\label{frozen-world-model-and-memory-placement}

We build on LingBot-World v2 \cite{gao2026lingbotworld2}. A variational autoencoder (VAE) maps video to and from latent space, where a diffusion Transformer (DiT) generates successive chunks through denoising. Each step uses the input image, text, camera poses, timestep, and historical KV. We change the history stored and read by the DiT's self-attention heads while keeping backbone weights frozen and using the same external conditioning.

Let $t$ index chunks, $s$ denoising steps, and $g=(\ell,h)$ a head $h$ in layer $\ell$. For this head, $H$ denotes the full KV history available before chunk $t$. The query $q_{t,s}^g$, derived from the current chunk's features, reads a representation of $H$. Queries change during denoising, while this stored representation remains fixed. In the diagrams, $Q$ collects current queries, $A$ denotes attention, and ``cond.'' denotes the image, text, camera, and timestep inputs.

Once a chunk is finalized, a DiT pass on its clean latents produces KV for the memory update (``Clean KV'' in Fig.~\ref{fig:method}(a)). These entries first enter a recent window $R$, preserving immediate context exactly, without compression. As $R$ advances, older entries leave it and become available for long-term memory construction.

\subsection{Complementary historical representations}
\label{sec:construction}

We construct long-term memory as entries leave $R$. The Exemplar Selector preserves detail by keeping representative original entries; the Summary Codec accumulates a summary of a broader span of history. These memories provide distinct representations of observations beyond $R$.

\paragraph{Exemplar Selector.}
The selector groups similar historical KV entries into \emph{association nodes}, retaining one original representative per node to form memory $E$. Matching uses compact descriptors: normalized fixed projections of keys and values. Key descriptors are computed before rotary positional encoding (RoPE), keeping its position-dependent rotation out of the similarity comparison.

An incoming entry joins its best-matching node when weighted key--value cosine similarity and within-node feature variation satisfy fixed thresholds; otherwise, it starts a new node. Accepted matches update descriptor statistics while preserving the node's earliest original KV and its position. The descriptors serve only to associate entries; attention reads the retained original KV.

To preserve early scene information, every token in the first latent frame initializes a separate node, and representatives from a protected initial span of frames remain available throughout generation. We select from the evolving history by scoring node $n$ as
\begin{equation}
p_n=\log(1+\nu_n)+\lambda_r r_n-\lambda_\delta\delta_n,
\label{eq:exemplar-priority}
\end{equation}
where $\nu_n$ counts assigned entries, $r_n$ is normalized recency, and $\delta_n$ measures variation among the node's matched descriptors. With nonnegative weights $\lambda_r$ and $\lambda_\delta$, the score favors repeated, recent, and consistent observations. We retain up to a prescribed number of highest-scoring representatives, then add protected entries not already selected. This final set determines the stored-KV cost. Matching and selection require no learned parameters.

\paragraph{Summary Codec.}
To represent history beyond the selected exemplars, the codec in Fig.~\ref{fig:method}(a) updates a compact state as new history arrives. A \emph{summary bank} contains $M$ state vectors, or \emph{slots}, denoted $U$ and initialized from learned states $U_0$. KV leaving $R$ after one clean update forms an \emph{update packet} $(K,V)$. The slots incorporate this packet through cross-attention followed by a feed-forward update:
\begin{equation}
\begin{aligned}
\widetilde U &= U+\sigma(g_w)\,\mathcal A_\theta(U,F_\theta(K,V)),\\
U^+ &= \widetilde U+\sigma(g_f)\,\operatorname{FFN}_\theta(\widetilde U).
\end{aligned}
\label{eq:writer}
\end{equation}
Here $\theta$ denotes codec parameters, $F_\theta$ projects packet features, and $\mathcal A_\theta$ uses slots as queries over those features. The feed-forward network $\operatorname{FFN}_\theta$ refines the updated slots, and learned sigmoid gates $\sigma(g_w),\sigma(g_f)$ control the two additive updates. Layer normalization $\operatorname{LN}_\theta$ and two affine decoders, written together as $D_\theta$, convert the resulting state into summary keys and values:
\begin{equation}
(K_S,V_S)=D_\theta\!\left(\operatorname{LN}_\theta(U^+)\right).
\label{eq:decode}
\end{equation}
Keys are decoded directly in the DiT's post-RoPE attention space. After a fixed number of packets, we retain the completed bank and start a new one from $U_0$. Each bank thus covers a bounded span, while the head's total summary storage grows with history length.

A summary serves different roles as the sole long-term branch and as a supplement to exemplars. We therefore train separate codecs $\theta_S$ and $\theta_{ES}$ with the same architecture, producing memories $S_S$ and $S_{ES}$. Their parameters form $\Theta=\{\theta_S,\theta_{ES}\}$. Within each layer, fixed groups of heads share projection parameters but retain head-specific initial slots and summary states.

\subsection{Partitioned readout}
\label{sec:readers}

Each head reads long-term history in one of three modes $m$: exemplar-only ($E$), summary-only ($S$), or joint ($ES$). Every mode also reads the recent window $R$ and current-chunk KV $C$ without compression, preserving immediate context.

S and ES additionally retain an uncompressed prefix $P$ from the first frames and exclude it from summary updates; E protects early information through its exemplars. ES reads $E^-=E\setminus P$, excluding exemplars already covered by $P$ to avoid duplicate attention contributions. Let $X_m$ denote the combined uncompressed, or \emph{exact}, context for mode $m$. Figure~\ref{fig:method}(b) and Table~\ref{tab:readers} separate this context from the historical branches; these parts form the \emph{memory partitions} read by the head.

\begin{table}[t]
\centering
\caption{Memory partitions per head. Every mode retains recent and current context exactly.}
\label{tab:readers}
\footnotesize
\setlength{\tabcolsep}{4pt}
\begin{tabular}{@{}lll@{}}
\toprule
Mode & Exact context $X_m$ & Long-term history \\
\midrule
$E$ & $R\cup C$ & $E$ \\
$S$ & $P\cup R\cup C$ & $S_S$ \\
$ES$ & $P\cup R\cup C$ & $E^-,\ S_{ES}$ \\
\bottomrule
\end{tabular}
\end{table}

We combine attention outputs computed within these partitions. Suppressing $t$, $s$, and $g$, let $a_A(q)$ be the attention output for query $q$ using partition $A$ alone. Its \emph{attention mass} $Z_A(q)$ is the sum of unnormalized attention weights, or exponentiated query--key scores. This mass determines the partition's contribution to the combined output.

An exemplar is one original entry, whereas a summary slot can represent many. The raw summary mass does not explicitly account for the number of original entries represented. We therefore apply \emph{count correction}: for bank $j$ compressing $N_j$ entries into $M_j$ slots, we use $Z_j^{\mathrm{corr}}=(N_j/M_j)Z_j^{\mathrm{raw}}$. This scales the bank's contribution without changing its internally normalized output. Count correction accounts for the number of represented entries; it does not reconstruct their query-dependent attention distribution.

For the summary partition, $Z_A$ sums corrected bank masses and $a_A$ averages bank outputs in proportion to those masses. The head then combines its available partitions as
\begin{equation}
\widehat a_m(q)=
\frac{\sum_{A\in\mathcal P_m}w_A Z_A(q)a_A(q)}
     {\sum_{A\in\mathcal P_m}w_A Z_A(q)},
\label{eq:reader}
\end{equation}
where $\mathcal P_m$ contains the partitions for mode $m$, and $\widehat a_m(q)$ is the head's output. Predefined weights $w_A$ set their relative scale for each mode and denoising step, with unit weight for exact context. The query-dependent masses $Z_A(q)$ determine their contributions. Exemplars and summaries can encode overlapping observations, so adding a branch changes how attention is divided among representations of the same history.

\subsection{Learning summaries by response matching}
\label{sec:training}

We train summaries to match full-history outputs at individual heads and at the model output (Fig.~\ref{fig:method}(c)). The same frozen DiT serves as a full-history \emph{teacher} and a compressed-history \emph{student}, both using memory derived from the same fixed observations. Examples cover motion, revisits, and stationary views, with queries sampled during denoising and at the clean pass. This exposes the summaries to different uses of stored history.

For a student output $\widehat y$ and teacher target $y$, we measure response error by normalized mean squared error:
\begin{equation}
\mathcal E(\widehat y,y)=
\frac{\operatorname{mean}[(\widehat y-y)^2]}
     {\max(\operatorname{mean}[y^2],\epsilon)}.
\label{eq:nmse}
\end{equation}
Normalization accounts for the teacher output's scale; $\epsilon>0$ prevents division by a near-zero mean squared magnitude.

\paragraph{Local response matching.}
Local matching isolates the effect of replacing a head's history. With queries and exact context held fixed, we compare its S and ES outputs with its full-history output. Original KV, queries, and teacher targets are treated as constants; gradients pass through the summaries to the codecs. Green tags in the figure denote this stop-gradient treatment.

Heads sharing codec projections can have different approximation errors. We therefore combine each group's mean error with a penalty on its largest errors, emphasizing poorly approximated heads. Averaging group losses within layer $\ell$ gives $\mathcal L_{\mathrm{local}}^{\ell,c}$ for summary role $c\in\{S,ES\}$.

\paragraph{Whole-model response matching.}
Local matching holds queries fixed, whereas changing a head's output can alter the queries used by later layers. We capture this interaction by also matching the final DiT prediction, using joint memory at every student head. Teacher and student receive identical latents, timestep, conditioning, and source history, but compute their own intermediate queries.

The final prediction is a flow vector describing how the current latent chunk should change during denoising. The whole-model loss $\mathcal L_{\mathrm{global}}$ compares the student's $Y_{ES}(\theta_{ES})$ with the fixed teacher target $Y_{\mathrm{full}}$ using Eq.~\eqref{eq:nmse}. Backpropagation through the student updates $\theta_{ES}$ while leaving DiT weights unchanged.

The objective combines both forms of supervision:
\begin{equation}
\mathcal L=\mathcal L_{\mathrm{global}}
+\frac{\lambda}{2L}\sum_{\ell=1}^{L}\bigl(
\mathcal L_{\mathrm{local}}^{\ell,S}
+\mathcal L_{\mathrm{local}}^{\ell,ES}\bigr).
\label{eq:training}
\end{equation}
Here $L$ is the number of layers, and averaging over layers and roles makes the local-supervision weight $\lambda\geq0$ independent of their count. Thus $\theta_S$ receives local supervision, while $\theta_{ES}$ receives both objectives. Gradients through successive bank updates train the codec to retain information for later queries. We then fix the trained codecs and select a memory mode for each head.

\subsection{Response-based Head Allocation}
\label{static-allocation-and-physical-storage}

With both summary roles trained, Response-based Head Allocation selects which memory each head receives. We \emph{calibrate} this choice by comparing E, S, and ES on fixed sample histories before deployment. For the set of all layer--heads $\mathcal G$, assigning $m_g\in\{E,S,ES\}$ to each $g\in\mathcal G$ defines a memory assignment $\mathbf m$. Its stored KV must satisfy $\mathcal C_{\mathrm{KV}}(\mathbf m)\leq B_{\mathrm{KV}}$ on these histories, where $\mathcal C_{\mathrm{KV}}$ counts bytes and $B_{\mathrm{KV}}$ is the budget. Head-level errors guide proposals for whole-model screening and video evaluation.

\paragraph{Response scores and structure selection.}
Calibration phases $\Phi$ cover motion, revisits, and stationary views. As in local training, each head's modes are compared using matched queries. Let $\bar{\mathcal E}_{g,m}^{\phi,z}$ be its mean response error from Eq.~\eqref{eq:nmse} for mode $m$, phase $\phi$, and state $z\in\{\mathrm{noisy},\mathrm{clean}\}$. Noisy and clean states correspond to denoising and the clean pass, respectively. The mode score is
\begin{equation}
c_g(m)=\sum_{\phi\in\Phi}\frac{\beta_\phi}{2}
\left(\bar{\mathcal E}_{g,m}^{\phi,\mathrm{noisy}}+
      \bar{\mathcal E}_{g,m}^{\phi,\mathrm{clean}}\right),
\label{eq:head-score}
\end{equation}
where $\beta_\phi\geq0$ and $\sum_\phi\beta_\phi=1$ weight the phases; noisy and clean states receive equal total weight. Lower scores indicate responses closer to full history on these samples.

Starting from a budget-satisfying assignment, we first propose coordinated changes to groups of heads within a layer. We estimate each head's benefit from exemplars by the score reduction from S to its better E or ES mode, then sum these benefits within groups. A low-benefit group receiving exemplars exchanges modes with an equally sized S group having greater benefit. The former switches to S; the latter takes the common E or ES mode with lower summed error. These exchanges redistribute exemplars while preserving the number of heads receiving them.

We refine promising assignments through individual-head exchanges and E/ES changes. These respectively redistribute exemplars at a finer scale and test whether summaries improve exemplar-based responses. Each change from $m_g$ to $m'$ contributes $c_g(m')-c_g(m_g)$ to the candidate's score change; lower total changes receive priority.

The local scores describe reads with fixed queries. To assess their combined effect, we rebuild each candidate's memory from the same clean history and run the frozen DiT on matched inputs, recomputing queries as in whole-model training. Candidates meeting limits on average and worst-event flow-prediction error against full history and on stored KV proceed to video evaluation, which selects the deployed assignment by generated-video quality.

\paragraph{Generation with the selected memory.}
\label{sec:storage}
Each head's mode remains fixed during generation, while its memory evolves after each chunk. The head maintains exact context and only its assigned historical branches. After a clean update, let $n_g(m_g)$ count its stored exact entries, exemplars, and decoded summary slots. Shared storage counts once and separate copies individually; temporary current-chunk KV is excluded. Memory retained between chunks costs
\begin{equation}
\mathcal C(\mathbf m)=\underbrace{2b\sum_{g\in\mathcal G}d_g n_g(m_g)}_{\mathcal C_{\mathrm{KV}}(\mathbf m)}
                    +\mathcal C_{\mathrm{aux}}(\mathbf m),
\label{eq:memory-cost}
\end{equation}
where each key and value has $d_g$ elements stored at $b$ bytes per element; the factor two counts the key and value. The auxiliary cost $\mathcal C_{\mathrm{aux}}$ includes codec parameters, summary states, and the descriptors and statistics maintained by the selector, counting shared tensors once. This separates the KV read by attention from the additional state needed to construct and update it.

\section{Experiments}
\label{sec:experiments}

We evaluate whether AptMem preserves generation quality while reducing memory and computation by adapting the use of summary and detail to individual heads. We compare generation quality and memory assignments, then examine revisits and generation costs.

\begingroup
\definecolor{RankFirst}{HTML}{A6CEF0}
\definecolor{RankSecond}{HTML}{D1E7F9}
\definecolor{RankThird}{HTML}{ECF5FC}
\begin{table}[t]
\centering
\caption{WBench Navigation158 (seed 42): five dimensions and official Overall. Qwen3.8-27B judges adherence and causality. All methods cover every applicable case. Scores are 0--100 (higher is better); shading marks \ranklegend{} and bold marks maxima.}
\label{tab:main}
\footnotesize
\setlength{\tabcolsep}{2pt}
\renewcommand{\arraystretch}{1.03}
\begin{tabular*}{\linewidth}{@{\extracolsep{\fill}}lRRRRR@{\extracolsep{0pt}\hspace{3pt}}|@{\hspace{3pt}}R@{}}
\toprule
Method & Qual. & Setting & Inter. & Cons. & Phys. & Overall \\
\midrule
Full-history KV & 80.81 & \cellcolor{RankThird}80.68 & \cellcolor{RankThird}81.83 & \cellcolor{RankSecond}83.74 & \cellcolor{RankSecond}63.62 & \cellcolor{RankSecond}78.13 \\
FIFO & 79.96 & 79.91 & 73.00 & 80.57 & 54.96 & 73.68 \\
Attention Sink & 80.59 & 79.10 & 80.11 & 81.73 & 60.58 & 76.42 \\
Deep Sink & 81.04 & 79.26 & 81.14 & \cellcolor{RankThird}82.90 & \cellcolor{RankThird}62.07 & \cellcolor{RankThird}77.28 \\
Deep Forcing & \cellcolor{RankThird}81.20 & 79.43 & \cellcolor{RankFirst}\textbf{82.34} & 82.86 & 58.52 & 76.87 \\
Relax Forcing & \cellcolor{RankFirst}\textbf{81.49} & \cellcolor{RankSecond}80.97 & \cellcolor{RankSecond}82.25 & 80.27 & 61.09 & 77.21 \\
WorldKV & 80.50 & 78.73 & 80.39 & 82.22 & 60.87 & 76.54 \\
\midrule
Ours & \cellcolor{RankSecond}81.21 & \cellcolor{RankFirst}\textbf{81.90} & 80.57 & \cellcolor{RankFirst}\textbf{84.10} & \cellcolor{RankFirst}\textbf{63.70} & \cellcolor{RankFirst}\textbf{78.30} \\
\bottomrule
\end{tabular*}
\end{table}

\begin{table}[t]
\centering
\caption{Memory ablations on Navigation158: the five dimensions in Table~\ref{tab:main}, plus the auxiliary Avg.$_{16}$ (mean of 16 individual metrics). Layer allocation matches the exemplar-head count; random and uniform layouts match all E/S/ES counts. Shading marks \ranklegend{}; bold marks maxima.}
\label{tab:ablation}
\footnotesize
\setlength{\tabcolsep}{2pt}
\renewcommand{\arraystretch}{1.03}
\begin{tabular*}{\linewidth}{@{\extracolsep{\fill}}lRRRRR@{\extracolsep{0pt}\hspace{3pt}}|@{\hspace{3pt}}R@{}}
\toprule
Configuration & Qual. & Setting & Inter. & Cons. & Phys. & Avg.$_{16}$ \\
\midrule
Full-history KV & 80.81 & 80.68 & \cellcolor{RankFirst}\textbf{81.83} & \cellcolor{RankSecond}83.74 & \cellcolor{RankSecond}63.62 & \cellcolor{RankSecond}80.99 \\
\midrule
All E & 80.78 & 80.44 & 80.91 & 82.74 & 62.05 & 80.38 \\
All S & \cellcolor{RankSecond}81.24 & \cellcolor{RankThird}81.22 & 81.14 & 82.85 & 59.65 & 80.63 \\
All ES & 81.06 & 80.43 & 80.91 & 83.27 & 61.01 & 80.77 \\
Layer allocation & 80.93 & 79.97 & 80.61 & 83.42 & 61.27 & 80.78 \\
\midrule
Random heads 1 & 81.13 & \cellcolor{RankSecond}81.40 & \cellcolor{RankThird}81.31 & 83.22 & 62.16 & 80.77 \\
Random heads 2 & 81.13 & 80.23 & \cellcolor{RankSecond}81.42 & 82.87 & 60.26 & 80.64 \\
Uniform heads & \cellcolor{RankFirst}\textbf{81.31} & 80.24 & 80.24 & \cellcolor{RankThird}83.54 & \cellcolor{RankThird}62.61 & \cellcolor{RankThird}80.96 \\
\midrule
Ours & \cellcolor{RankThird}81.21 & \cellcolor{RankFirst}\textbf{81.90} & 80.57 & \cellcolor{RankFirst}\textbf{84.10} & \cellcolor{RankFirst}\textbf{63.70} & \cellcolor{RankFirst}\textbf{81.24} \\
\bottomrule
\end{tabular*}
\end{table}

\endgroup
\begin{table}[t]
\centering
\caption{Single-B200 efficiency with FlashAttention-2 reference attention (381 frames, $832\times464$): mean warmed latency, two-run maximum NVML peak, and final retained BF16 KV payload as GiB and a fraction of full history. Lower is better.}
\label{tab:efficiency}
\footnotesize
\setlength{\tabcolsep}{2pt}
\renewcommand{\arraystretch}{1.03}
\begin{tabular*}{\linewidth}{@{\extracolsep{\fill}}lrrrr@{}}
\toprule
Method & Latency (s) & Peak (GiB) & KV (GiB) & KV/Full (\%) \\
\midrule
Full-history KV & 210.81 & 155.60 & 110.45 & 100.00 \\
FIFO & 136.22 & 76.16 & 24.16 & 21.88 \\
Attention Sink & 134.63 & 76.16 & 24.16 & 21.88 \\
Deep Sink & 139.34 & 77.06 & 24.16 & 21.88 \\
Deep Forcing & 128.63 & 80.19 & 18.41 & 16.67 \\
Relax Forcing & 98.80 & 155.65 & 110.45 & 100.00 \\
WorldKV & 118.10 & 135.07 & 73.63 & 66.67 \\
\midrule
Ours & 149.48 & 89.32 & 27.34 & 24.76 \\
\bottomrule
\end{tabular*}
\end{table}

\begin{figure}[t]
\centering
\includegraphics[width=\linewidth]{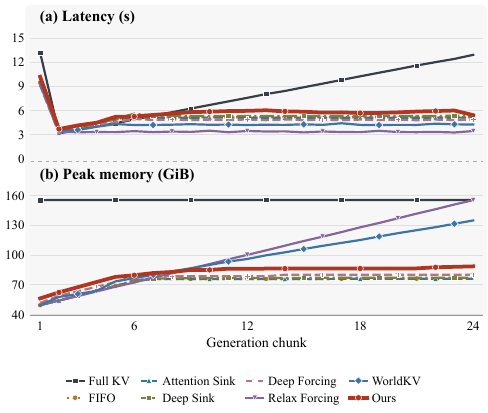}
\caption{Costs over 24 generation chunks (381 frames): (a) time between clean-history commits and (b) peak GPU memory. The first interval includes conditioning; VAE decoding follows the last.}
\label{fig:efficiency-blocks}
\end{figure}

\subsection{Experimental Setup}
\label{sec:experimental-setup}

\paragraph{Evaluation protocol.}
We evaluate on WBench's 158 navigation cases using the frozen 14B LingBot-World v2 backbone in its causal four-step configuration \cite{gao2026lingbotworld2,ying2026wbench}. All methods share the benchmark inputs, camera trajectories, generation seed, and video lengths of 189--573 frames at 24 fps. We use WBench's official dimension grouping with its Qwen3.8-27B beta judge. Our primary comparisons use Quality, Setting, Interaction, Consistency, and Physical, whose equal-weight mean gives Overall (Table~\ref{tab:main}). For the ablations in Table~\ref{tab:ablation}, Avg.$_{16}$ is an auxiliary equal-weight mean of 16 individual metric means; their breakdown is provided in the supplementary material. Aggregation uses unrounded means; scores are displayed on a 0--100 scale with two decimals, and higher is better. All main-table comparisons cover every applicable Navigation158 case.

\paragraph{Baselines.}
We compare seven memory baselines on the same frozen backbone. Full-history KV retains all past KV; first-in, first-out (FIFO) keeps a recent window. Attention Sink adds initial tokens following StreamingLLM \cite{xiao2024efficient}. Deep Sink uses the persistent-sink component of Deep Forcing, with an enlarged sink region and realigned temporal RoPE; Deep Forcing additionally selects history through participation in recent attention \cite{yi2025deepforcing}. Relax Forcing \cite{zhao2026relaxforcing} and WorldKV \cite{yi2026worldkv} are adapted to the same backbone. Quality evaluation uses each method's history configuration; efficiency profiling keeps all retained history on the GPU.

\subsection{Quantitative Comparison}
\label{sec:quantitative-comparison}

AptMem achieves the highest Overall score (78.30) among the eight methods in Table~\ref{tab:main}, improving four of the five dimensions over Full KV. Its strong Setting and Consistency scores suggest that selective historical context can preserve scene content and coherence as generation proceeds. The following ablations examine how the two memory forms and their placement contribute to this result.

\subsection{Ablation Studies}
\label{sec:ablation-studies}

\paragraph{Complementary historical representations.}
Table~\ref{tab:ablation} first compares three uniform memory assignments: protected exemplars at every head (All E), summaries at every head (All S), and both at every head (All ES). All configurations using summaries share the same codec checkpoint. All ES achieves the highest Consistency among these three, accompanied by a higher auxiliary Avg.$_{16}$. This pattern supports the complementarity of original visual evidence and compressed context: summaries can represent history beyond the selected entries, while exemplars retain details that are difficult to compress.

Selecting each head's representation improves Consistency further over All ES. The head-level response contrasts in Fig.~\ref{fig:head-diagnostics} help explain why: adding a summary reduces some heads' errors against full history and increases others. Response-based Head Allocation uses these differences to propose where to combine the representations, then evaluates their joint effect on the model and generated videos.

\paragraph{Head-level allocation.}
To test whether this choice should vary within a layer, we compare our head-level assignment with a control that uses one memory mode per layer. Both supply exemplars to 800 heads, but the layer-level control supplies summaries to more heads. Our higher Consistency and Physical scores support choosing representations for individual heads within each layer.

We next hold the numbers of E, S, and ES heads fixed and change their placement. Two random assignments and a uniform assignment use the same codec weights and generation seed as ours. Our calibrated assignment achieves higher Consistency and Physical scores than all three, along with the highest auxiliary Avg.$_{16}$ in Table~\ref{tab:ablation}. Because these controls share the same mixture of memory types, the result supports adapting their placement to each head's response.

\subsection{Qualitative Analysis}
\label{sec:qualitative-analysis}

\paragraph{Revisiting specific visual evidence.}
Figure~\ref{fig:revisit} follows a turn-and-return trajectory at a city intersection. The red car remains recognizable across methods at the displayed revisit, while the surrounding buildings and street composition reveal larger differences. Ours more closely recovers the initial skyline and the street framing behind the car. Full KV changes the arrangement of the distant buildings, and several compressed baselines introduce larger shifts in the facades, lighting, or viewpoint. This comparison illustrates why world-model memory should preserve both subject identity and surrounding spatial layout through camera motion.

\begin{figure}[t]
\centering
\includegraphics[width=\linewidth]{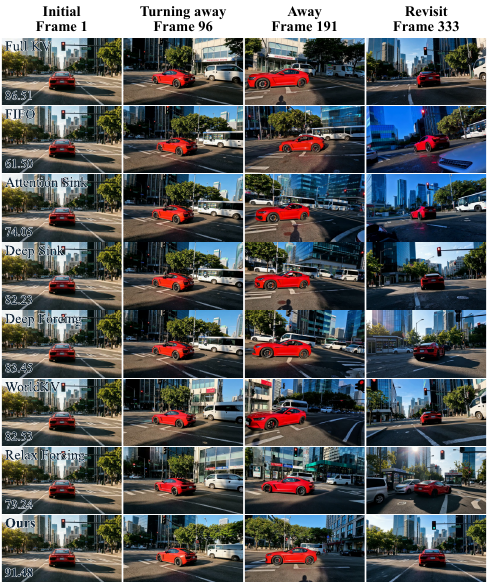}
\caption{City-intersection revisit (case 46) with matched inputs, commands, and frame indices. Ours better preserves the skyline and street composition. Labels: case-level spatial consistency (0--100).}
\label{fig:revisit}
\end{figure}

\paragraph{What the allocation retains.}
Figure~\ref{fig:head-diagnostics}(a) shows the deployed assignment, with groups of heads sharing a mode and joint memory used selectively. Panels (b)--(c) show local response preferences: replacing summaries with exemplars reduces error for many heads, whereas adding summaries to exemplars helps some heads and perturbs others. These differences favor assigning complementary representations where they improve a head's response. The maps cover 15 observations from three calibration episodes on a shared symmetric log scale, linear within $\pm0.005$.

Response-based Head Allocation uses these local preferences to propose group-level changes, then refines individual heads within each layer. Whole-model screening recomputes queries to assess the combined changes. The resulting mask connects calibration response fidelity to the historical representations retained during generation.

\begin{figure}[t]
\centering
\includegraphics[width=\linewidth]{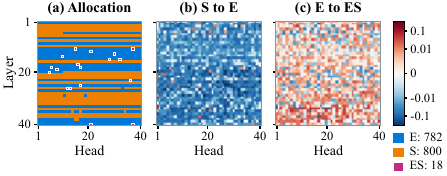}
\caption{Head allocation and local response costs. (a) Deployed E/S/ES mask. (b) $c_g(E)-c_g(S)$ and (c) $c_g(ES)-c_g(E)$ on calibration histories. Blue favors the destination mode; red favors the source. Both maps share a symmetric log color scale.}
\label{fig:head-diagnostics}
\end{figure}

\subsection{Efficiency}
\label{sec:efficiency}

\paragraph{Protocol.}
We profile all methods on the same 381-frame case with seed 137 and matching generation settings, using one B200 per run with GPU-resident history. Each configuration receives one warm-up followed by two timed generations. Table~\ref{tab:efficiency} reports mean generation latency, the maximum sampled GPU-memory usage across the two runs, and final retained KV. Full KV and Ours both use FlashAttention-2 reference attention. Figure~\ref{fig:efficiency} combines these cost measurements with Navigation158 quality.

\vspace{7pt}
\paragraph{Time and memory.}
Our method runs $1.41\times$ as fast as Full KV while reducing peak GPU memory by 42.6\% and retaining roughly one quarter of its KV payload. The chunk curves in Fig.~\ref{fig:efficiency-blocks} show how this benefit develops: Full KV becomes more expensive as history accumulates, while our chunk latency stays relatively stable after conditioning. Compact history reduces the growing read workload; the same configuration preserves full-history-level aggregate quality on Navigation158.

The other methods illustrate the different costs of retaining and reading history. Relax Forcing and WorldKV generate faster in this profile while retaining larger KV stores; FIFO and sink-based methods use less GPU memory. Our method achieves higher Navigation158 Overall than these alternatives and preserves full-history-level aggregate quality with substantially less memory than Full KV.

\vspace{7pt}
\section{Conclusion}
\label{sec:conclusion}
Autoregressive video world models benefit from memory adapted to how their attention heads use history. AptMem combines visual detail retained by its Exemplar Selector with broader temporal summaries learned by its Summary Codec. Calibration selects which forms each head reads using response error relative to full history, retained-KV storage, and video evaluation. The resulting memory achieves aggregate quality comparable to Full KV on Navigation158, with lower latency and peak GPU memory in separate profiling.

\clearpage %
\endgroup

\clearpage
\appendix
\onecolumn
\makeatletter
\setlength{\@fptop}{0pt}
\setlength{\@fpbot}{0pt plus 1fil}
\makeatother
\setcounter{table}{0}
\renewcommand{\thetable}{A\arabic{table}}
\renewcommand{\theHtable}{appendix.\arabic{table}}
\setcounter{figure}{0}
\renewcommand{\thefigure}{A\arabic{figure}}
\renewcommand{\theHfigure}{appendix.\arabic{figure}}
\numberwithin{equation}{section}
\renewcommand{\theHequation}{appendix.\thesection.\arabic{equation}}
\definecolor{RankFirst}{HTML}{A6CEF0}
\definecolor{RankSecond}{HTML}{D1E7F9}
\definecolor{RankThird}{HTML}{ECF5FC}

\section{Additional revisit comparisons}
\label{sec:qualitative-comparisons}

We compare four additional scenes and a challenging crystalline hall. All eight methods share the input image, camera commands, and generation seed 42. Columns show complete, unretouched frames at matched indices, following specific objects and their surrounding layout through a camera turn.

\begin{figure}[ht]
\centering
\includegraphics[width=\textwidth]{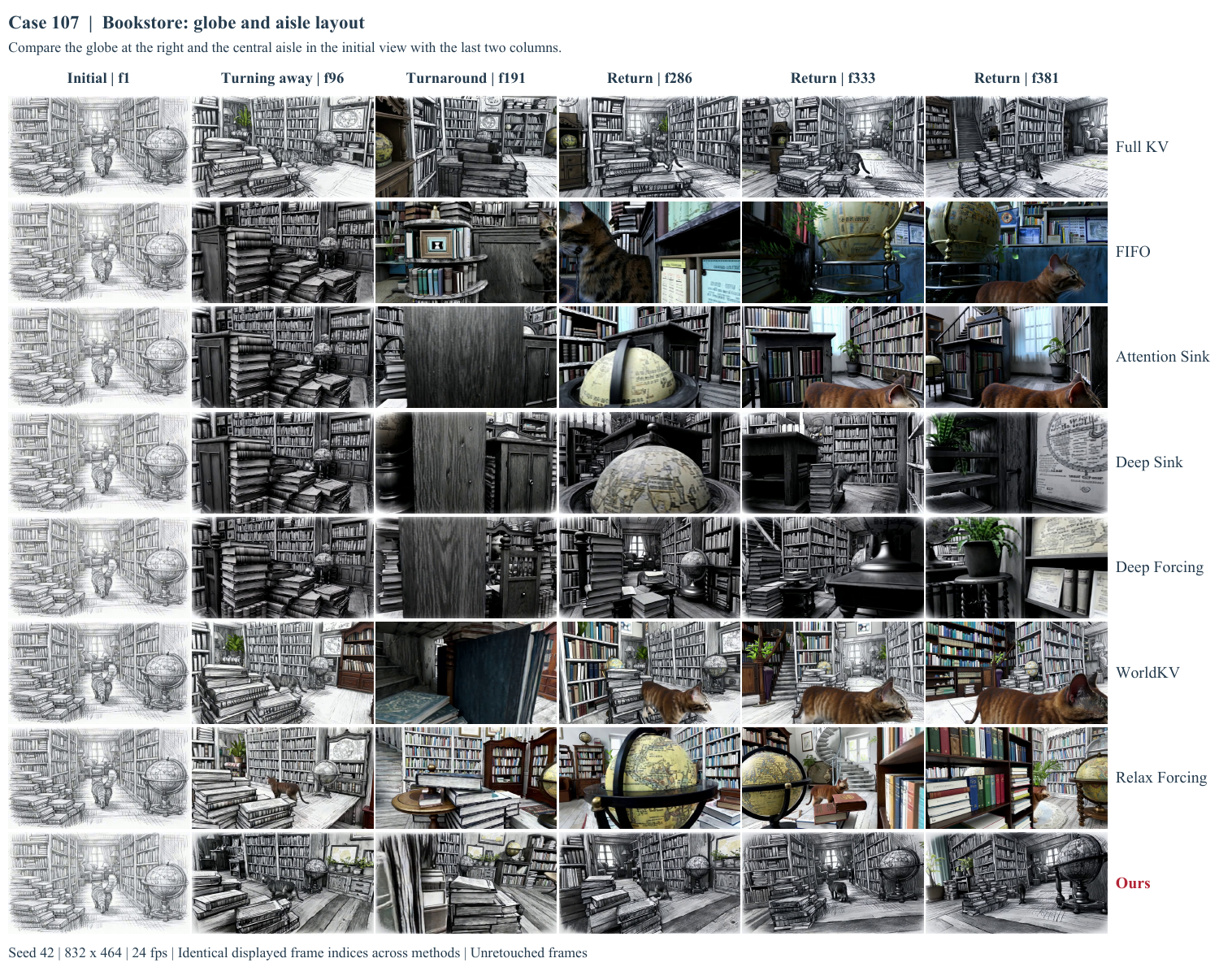}
\caption{\textbf{Bookstore (case 107).} Ours recovers the globe to the right of the central aisle. Full KV changes its placement and scale, while several compressed baselines change the framing or rendering style.}
\label{fig:revisit-bookstore}
\end{figure}

\clearpage
\begin{figure}[ht]
\centering
\includegraphics[width=\textwidth]{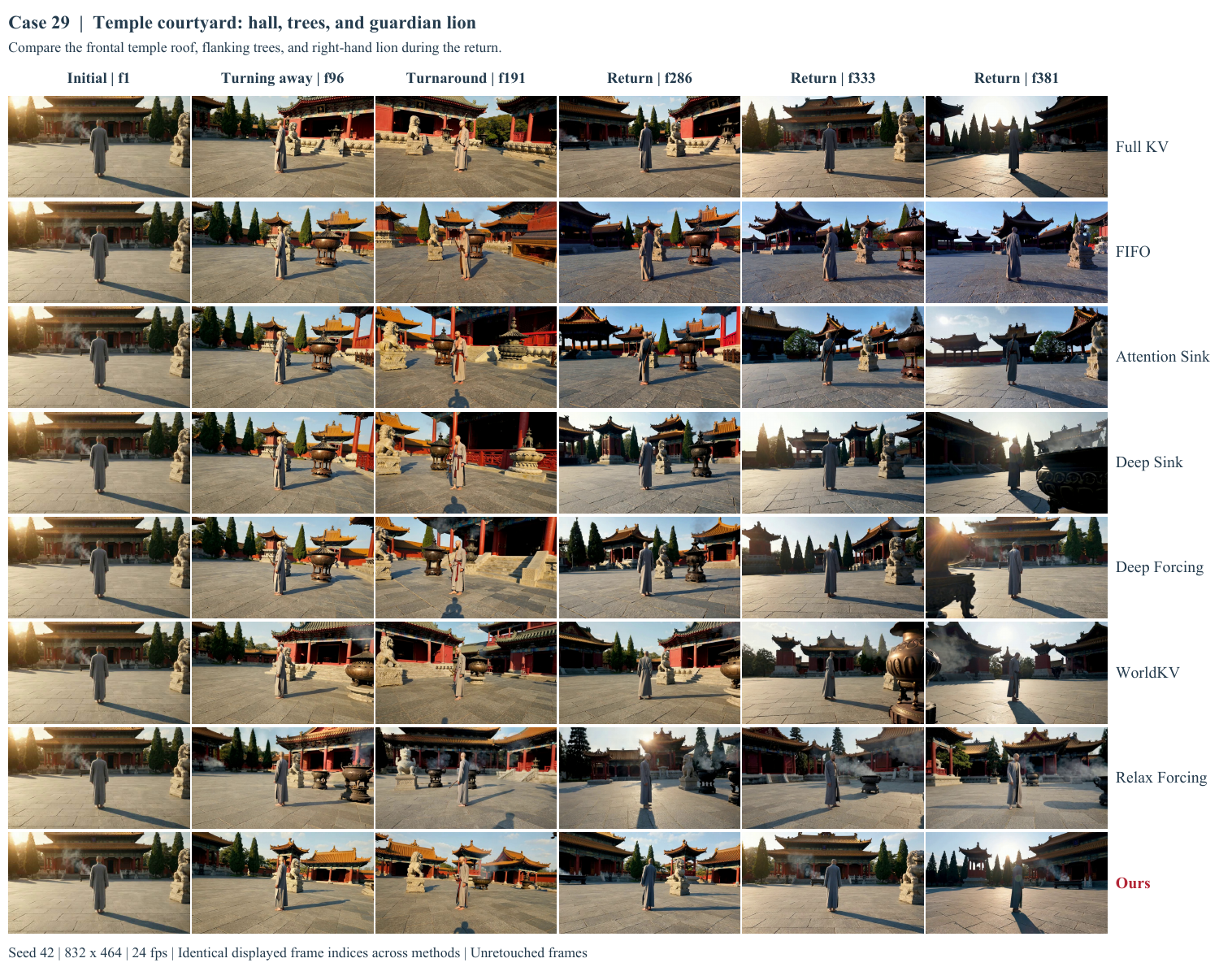}
\caption{\textbf{Temple courtyard (case 29).} The roof, flanking trees, and right-hand guardian lion provide references for scene layout. Ours and Full KV recover a recognizable frontal arrangement at frame 333; several compressed baselines shift the hall or foreground.}
\label{fig:revisit-temple}
\end{figure}

\clearpage
\begin{figure}[ht]
\centering
\includegraphics[width=\textwidth]{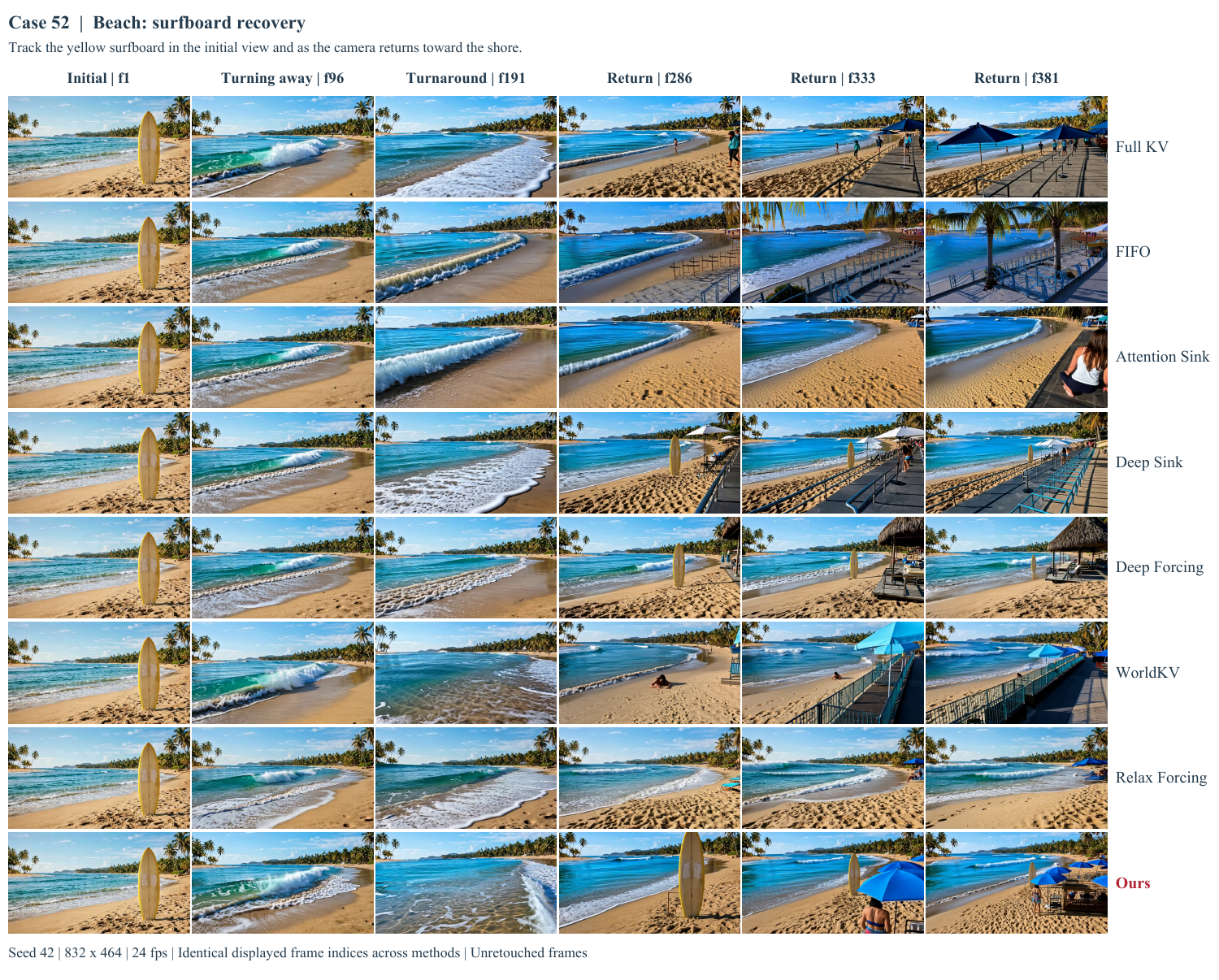}
\caption{\textbf{Beach (case 52).} Ours recovers the yellow surfboard at frame 286. Full KV, FIFO, Attention Sink, WorldKV, and Relax Forcing omit it at that moment. Deep Sink and Deep Forcing also recover a board, with changes to the surrounding scene.}
\label{fig:revisit-beach}
\end{figure}

\clearpage
\begin{figure}[ht]
\centering
\includegraphics[width=\textwidth]{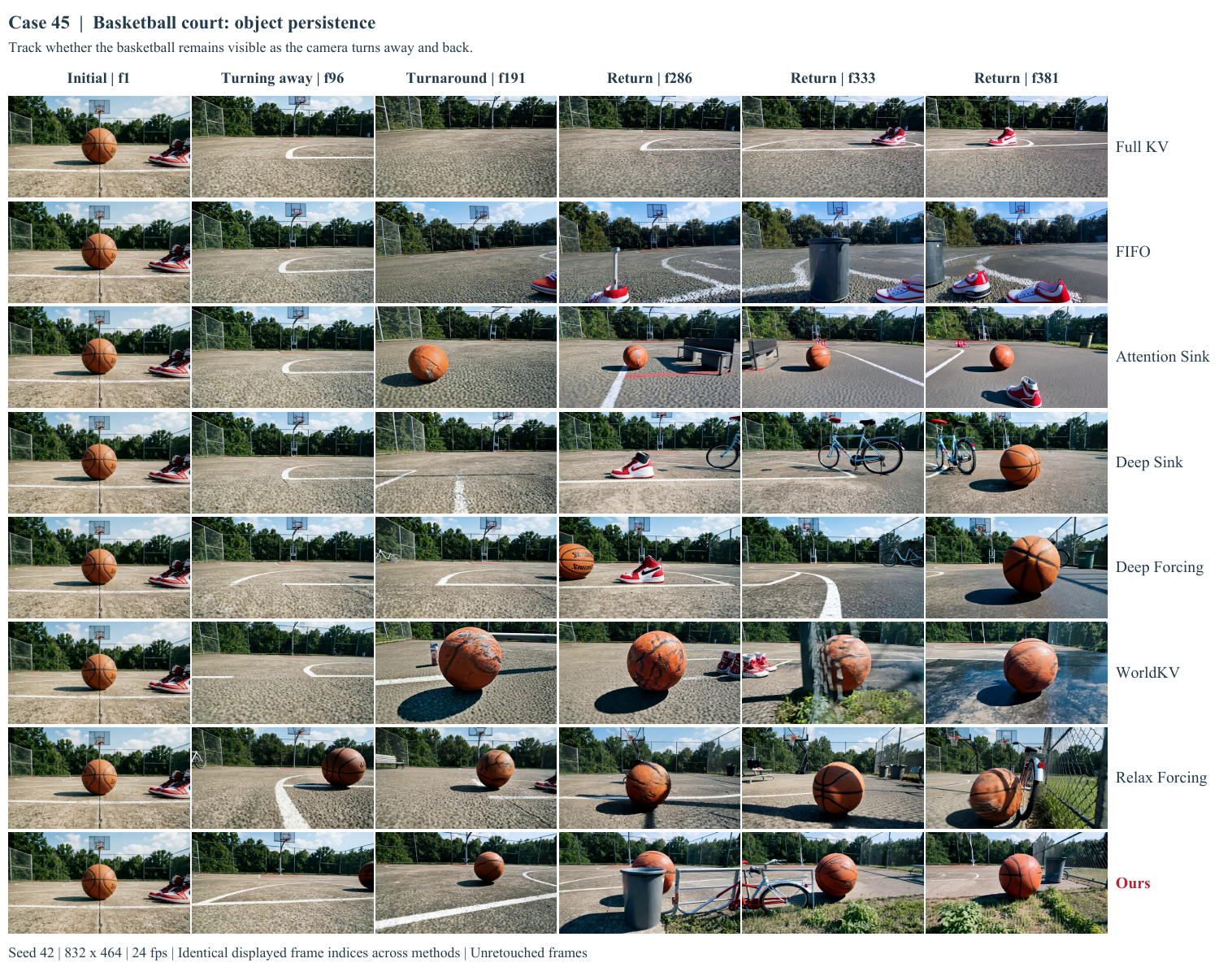}
\caption{\textbf{Basketball court (case 45).} Ours preserves a recognizable ball in the later views. Full KV returns to the court and shoes without the ball in the displayed frames; WorldKV and Relax Forcing change its texture or shape.}
\label{fig:revisit-basketball}
\end{figure}

\clearpage
\subsection{Revisit errors: appearance and spatial layout}
\label{sec:qualitative-failures}
\begin{figure}[ht]
\centering
\includegraphics[width=\textwidth]{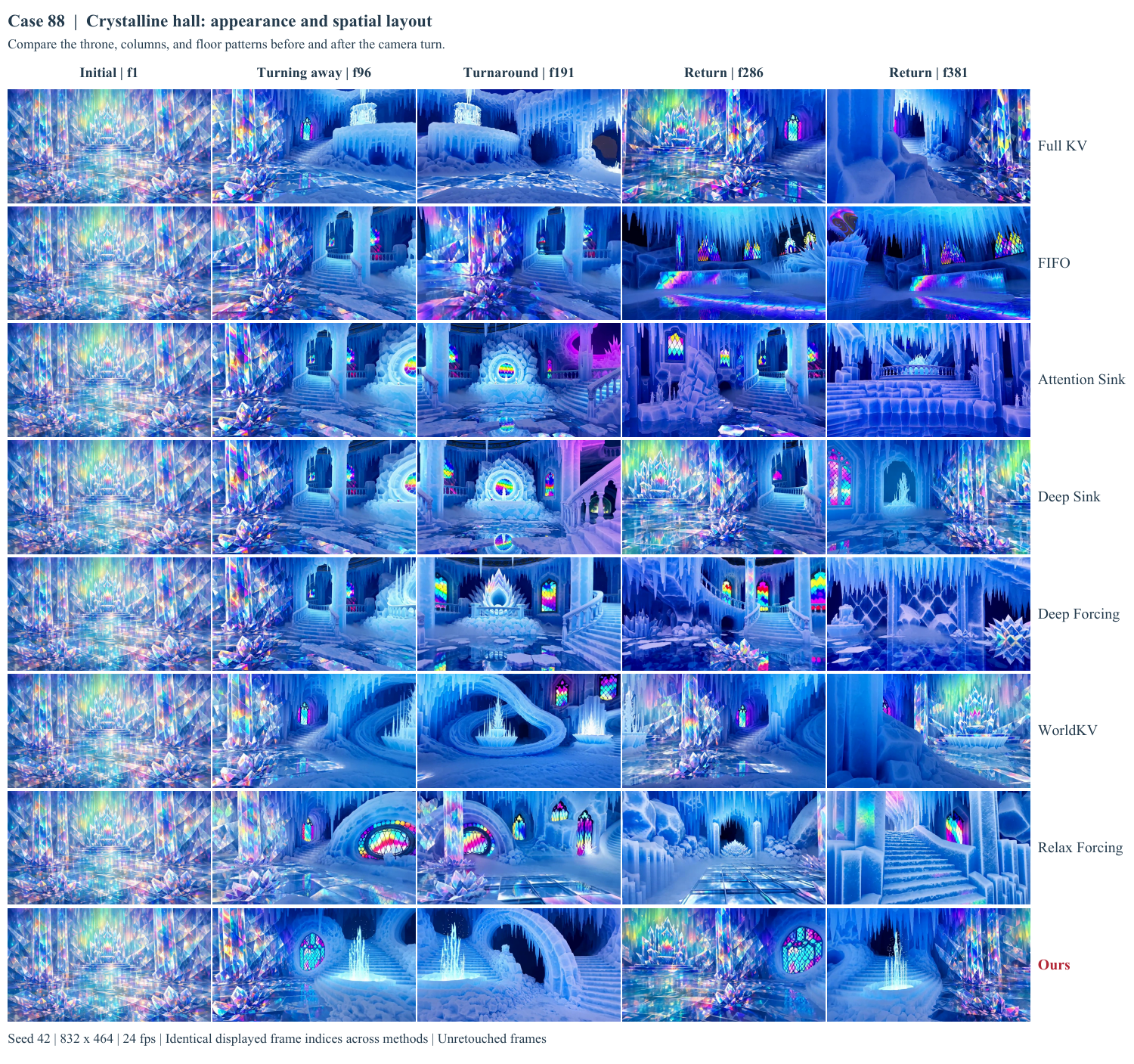}
\caption{\textbf{Crystalline hall (case 88).} Ours retains the colorful throne and crystalline appearance but changes the staircase and stained-glass arrangement. Full KV and Deep Sink also recover familiar elements with altered geometry. These errors distinguish appearance retention from recovery of spatial layout.}
\label{fig:revisit-extra}
\end{figure}

\clearpage
\section{Complete quantitative results}
\label{sec:baseline-details}
\label{sec:ablation-details}

\subsection{Evaluation protocol and baseline metrics}
\label{sec:reproducibility}
All comparisons use Navigation158, generation seed 42, and complete benchmark trajectories. We use the same Qwen3.8-27B beta judge checkpoint and scoring code across methods.\footnote{\href{https://github.com/meituan-longcat/WBench/blob/edc4e80e642baac4f2b5764dec9f1a491200af8f/docs/QWEN_JUDGE.md}{Official Qwen judge protocol at the evaluated revision}.}
Overall averages five dimension scores, each an equal-weight mean of its constituent metrics: Quality (six), Setting (two), Interaction (NavScore), Consistency (eight), and Physical (two). Avg.$_{16}$ averages the 16 metric means in Table~\ref{tab:local-metrics}, including HPSv3~\cite{ma2025hpsv3} and excluding the three Qwen metrics. Aggregation uses unrounded values; displayed scores are on a 0--100 scale.
Metric eligibility is identical across methods. Perspective/subject consistency use 103 cases and spatial metrics 60; other local metrics use 158. NavScore averages accuracy on 158 cases and trajectory consistency on 147. Scene adherence, subject adherence, and causal fidelity use 158, 74, and 50 cases, respectively.

\begin{table}[!ht]
\centering
\caption{Individual metrics for the main baseline comparison. Scores are 0--100 (higher is better); Avg.$_{16}$ averages these 16 metrics. Shading marks \ranklegend{}; bold marks maxima.}
\label{tab:local-metrics}
\footnotesize
\setlength{\tabcolsep}{3.0pt}
\renewcommand{\arraystretch}{1.03}
\begin{tabular*}{\textwidth}{@{\extracolsep{\fill}}lCCCCCCCC@{\extracolsep{0pt}\hspace{4pt}}|@{\hspace{4pt}}C@{}}
\toprule
\multicolumn{10}{c}{\textbf{Scene structure, viewpoint, and navigation}} \\
\midrule
\makecell[l]{Method} & \makecell[c]{Gated\\spatial} & \makecell[c]{Spatial} & \makecell[c]{Geometry} & \makecell[c]{Photo.\\cons.} & \makecell[c]{Persp.\\cons.} & \makecell[c]{Subject\\cons.} & \makecell[c]{NavScore} & \multicolumn{2}{c}{\makecell[c]{Visual\\plaus.}} \\
\midrule
Full-history KV & \cellcolor{RankSecond}77.77 & \cellcolor{RankThird}77.80 & \cellcolor{RankFirst}\textbf{83.28} & \cellcolor{RankThird}78.07 & \cellcolor{RankFirst}\textbf{80.02} & \cellcolor{RankSecond}86.97 & \cellcolor{RankThird}81.83 & \multicolumn{2}{c}{\cellcolor{RankFirst}\textbf{59.22}} \\
FIFO & 69.98 & 69.98 & \cellcolor{RankThird}81.95 & \cellcolor{RankSecond}78.10 & 75.38 & 85.53 & 73.00 & \multicolumn{2}{c}{56.33} \\
Attention Sink & 71.91 & 71.91 & \cellcolor{RankSecond}82.84 & 77.54 & 77.78 & 85.98 & 80.11 & \multicolumn{2}{c}{57.56} \\
Deep Sink & 76.13 & 76.68 & 80.92 & 77.20 & 78.88 & \cellcolor{RankThird}86.57 & 81.14 & \multicolumn{2}{c}{\cellcolor{RankThird}59.05} \\
Deep Forcing & \cellcolor{RankThird}76.82 & \cellcolor{RankSecond}77.96 & 81.34 & 75.64 & \cellcolor{RankSecond}79.79 & 86.28 & \cellcolor{RankFirst}\textbf{82.34} & \multicolumn{2}{c}{58.70} \\
Relax Forcing & 76.00 & 76.51 & 79.51 & 74.68 & 78.90 & 85.59 & \cellcolor{RankSecond}82.25 & \multicolumn{2}{c}{58.03} \\
WorldKV & 74.31 & 74.31 & 81.38 & 77.71 & 77.26 & 85.71 & 80.39 & \multicolumn{2}{c}{57.66} \\
\midrule
Ours & \cellcolor{RankFirst}\textbf{77.88} & \cellcolor{RankFirst}\textbf{78.06} & \cellcolor{RankFirst}\textbf{83.28} & \cellcolor{RankFirst}\textbf{78.45} & \cellcolor{RankThird}79.12 & \cellcolor{RankFirst}\textbf{87.30} & 80.57 & \multicolumn{2}{c}{\cellcolor{RankSecond}59.19} \\
\midrule
\multicolumn{10}{c}{\textbf{Visual quality and temporal consistency}} \\
\midrule
\makecell[l]{Method} & \makecell[c]{Aesthetic} & \makecell[c]{Imaging} & \makecell[c]{Anti-\\flicker} & \makecell[c]{Dynamic\\degree} & \makecell[c]{Motion\\smooth.} & \makecell[c]{HPSv3} & \makecell[c]{Backgr.\\cons.} & \makecell[c]{Segment\\cont.} & \makecell[c]{Avg.$_{16}$} \\
\midrule
Full-history KV & 63.91 & 66.80 & 91.21 & \cellcolor{RankSecond}99.37 & 96.38 & 67.20 & 89.82 & 96.20 & \cellcolor{RankSecond}80.99 \\
FIFO & 62.86 & 66.17 & \cellcolor{RankFirst}\textbf{92.82} & 97.47 & \cellcolor{RankFirst}\textbf{96.85} & 63.57 & 88.70 & 94.94 & 78.35 \\
Attention Sink & 63.55 & 66.60 & \cellcolor{RankSecond}91.36 & \cellcolor{RankSecond}99.37 & \cellcolor{RankSecond}96.55 & 66.13 & 89.02 & \cellcolor{RankThird}96.84 & 79.69 \\
Deep Sink & \cellcolor{RankThird}64.51 & \cellcolor{RankFirst}\textbf{67.16} & 90.82 & \cellcolor{RankThird}98.73 & 96.28 & \cellcolor{RankThird}68.72 & \cellcolor{RankSecond}90.01 & \cellcolor{RankThird}96.84 & 80.60 \\
Deep Forcing & \cellcolor{RankSecond}64.76 & \cellcolor{RankSecond}67.10 & 90.60 & \cellcolor{RankSecond}99.37 & 95.84 & \cellcolor{RankSecond}69.51 & \cellcolor{RankFirst}\textbf{90.08} & 94.94 & \cellcolor{RankThird}80.69 \\
Relax Forcing & \cellcolor{RankFirst}\textbf{65.39} & 66.74 & 90.49 & \cellcolor{RankFirst}\textbf{100.00} & 95.59 & \cellcolor{RankFirst}\textbf{70.70} & 89.92 & 81.01 & 79.46 \\
WorldKV & 63.43 & 66.17 & \cellcolor{RankThird}91.32 & \cellcolor{RankFirst}\textbf{100.00} & 96.49 & 65.58 & 89.00 & \cellcolor{RankSecond}98.10 & 79.93 \\
\midrule
Ours & 64.30 & \cellcolor{RankThird}67.06 & 91.28 & \cellcolor{RankFirst}\textbf{100.00} & \cellcolor{RankThird}96.54 & 68.10 & \cellcolor{RankThird}90.00 & \cellcolor{RankFirst}\textbf{98.73} & \cellcolor{RankFirst}\textbf{81.24} \\
\bottomrule
\end{tabular*}
\end{table}

\subsection{Robustness across generation seeds}
\label{sec:seed-robustness}

We further evaluate AptMem and Full KV on Navigation158 using three additional generation seeds.
Both methods use matched inputs and generation settings for each seed. Table~\ref{tab:multi-seed} reports the mean scores across the three seeds.
Across the three additional seeds, AptMem maintains aggregate quality comparable to Full KV, with a mean Overall score of 77.80 versus 77.77. These results further support the main finding that head-specific memory allocation preserves full-history-level quality with substantially lower memory cost.

\begin{table}[htp]
\centering
\small
\setlength{\tabcolsep}{5pt}
\renewcommand{\arraystretch}{1.08}
\caption{Navigation158 results averaged over three additional generation seeds.
Scores are 0--100 (higher is better); bold marks maxima.}
\label{tab:multi-seed}
\resizebox{0.4\columnwidth}{!}{
\begin{tabular}{@{}lrrrrrr@{}}
\toprule
Method & Qual. & Setting & Inter. &
Cons. & Phys. & Overall \\
\midrule
Full KV & 80.90 & 78.93 & \textbf{81.43} &
\textbf{83.93} & \textbf{63.63} & 77.77 \\
Ours & \textbf{81.07} & \textbf{79.80} & 81.27 &
83.53 & 63.30 & \textbf{77.80} \\
\bottomrule
\end{tabular}}
\end{table}

\subsection{Memory representations and head allocation}

Table~\ref{tab:ablation-full} expands the main ablations. All E, All S, and All ES assign one representation to all heads. Layer allocation uses 9 E, 20 S, and 11 ES layers: 360 E / 800 S / 440 ES heads. It matches our 800 exemplar-bearing heads while retaining summaries at more heads. Random and uniform assignments instead match our complete 782 E / 800 S / 18 ES counts; random-mask seeds are 2026110601 and 2026110602. All summary-based configurations share the same codec checkpoint.

All E better preserves geometry than All S, while All S gives stronger perceptual and spatial-similarity scores. All ES improves segment continuity over either alone. Our calibrated placement further improves geometry, segment continuity, and causal fidelity over layer, random, and uniform allocations, supporting the use of summary and detail according to each head's response.

\begin{table}[!ht]
\centering
\caption{Memory representations and head allocation: 16 local and three Qwen metrics, with Avg.$_{16}$ and Overall. Scores are 0--100 (higher is better). Shading marks \ranklegend{}; bold marks maxima.}
\label{tab:ablation-full}
\footnotesize
\setlength{\tabcolsep}{3pt}
\renewcommand{\arraystretch}{1.12}
\begin{tabular*}{\textwidth}{@{\extracolsep{\fill}}lCCCCCCCC@{\extracolsep{0pt}\hspace{7pt}}|@{\hspace{7pt}}C@{}}
\toprule
\multicolumn{10}{c}{\textbf{Scene structure, viewpoint, and navigation}} \\
\midrule
\makecell[c]{Configuration} & \makecell[c]{Gated\\spatial} & \makecell[c]{Spatial} & \makecell[c]{Geometry} & \makecell[c]{Photo.\\cons.} & \makecell[c]{Persp.\\cons.} & \makecell[c]{Subject\\cons.} & \makecell[c]{NavScore} & \multicolumn{2}{c}{\makecell[c]{Visual\\plaus.}} \\
\midrule
Full-history KV & \cellcolor{RankThird}77.77 & \cellcolor{RankThird}77.80 & \cellcolor{RankFirst}\textbf{83.28} & \cellcolor{RankThird}78.07 & \cellcolor{RankSecond}80.02 & \cellcolor{RankSecond}86.97 & \cellcolor{RankFirst}\textbf{81.83} & \multicolumn{2}{c}{\cellcolor{RankFirst}\textbf{59.22}} \\
\midrule
All E & 75.50 & 75.52 & \cellcolor{RankSecond}82.21 & \cellcolor{RankSecond}78.09 & 78.24 & 86.46 & 80.91 & \multicolumn{2}{c}{58.65} \\
All S & \cellcolor{RankThird}77.77 & 77.78 & 79.35 & 77.06 & 78.64 & 86.78 & 81.14 & \multicolumn{2}{c}{58.62} \\
All ES & 77.63 & 77.64 & 80.96 & 77.69 & 78.86 & 86.73 & 80.91 & \multicolumn{2}{c}{\cellcolor{RankThird}58.98} \\
Layer allocation & \cellcolor{RankFirst}\textbf{78.53} & \cellcolor{RankFirst}\textbf{78.61} & 80.80 & 77.73 & 78.71 & 86.84 & 80.61 & \multicolumn{2}{c}{58.91} \\
\midrule
Random heads 1 & 77.47 & 77.72 & 80.55 & 77.33 & \cellcolor{RankThird}79.23 & 86.71 & \cellcolor{RankThird}81.31 & \multicolumn{2}{c}{58.53} \\
Random heads 2 & 76.22 & 76.44 & 80.11 & 77.39 & 78.72 & 86.80 & \cellcolor{RankSecond}81.42 & \multicolumn{2}{c}{58.97} \\
Uniform heads & 77.42 & 77.43 & \cellcolor{RankThird}82.09 & 77.65 & \cellcolor{RankFirst}\textbf{80.04} & \cellcolor{RankThird}86.90 & 80.24 & \multicolumn{2}{c}{58.96} \\
\midrule
Ours & \cellcolor{RankSecond}77.88 & \cellcolor{RankSecond}78.06 & \cellcolor{RankFirst}\textbf{83.28} & \cellcolor{RankFirst}\textbf{78.45} & 79.12 & \cellcolor{RankFirst}\textbf{87.30} & 80.57 & \multicolumn{2}{c}{\cellcolor{RankSecond}59.19} \\
\midrule
\multicolumn{10}{c}{\textbf{Visual quality and temporal consistency}} \\
\midrule
\makecell[c]{Configuration} & \makecell[c]{Aesthetic} & \makecell[c]{Imaging} & \makecell[c]{Anti-\\flicker} & \makecell[c]{Dynamic\\degree} & \makecell[c]{Motion\\smooth.} & \makecell[c]{HPSv3} & \makecell[c]{Backgr.\\cons.} & \makecell[c]{Segment\\cont.} & \makecell[c]{Avg.$_{16}$} \\
\midrule
Full-history KV & 63.91 & 66.80 & \cellcolor{RankThird}91.21 & \cellcolor{RankSecond}99.37 & \cellcolor{RankThird}96.38 & 67.20 & 89.82 & 96.20 & \cellcolor{RankSecond}80.99 \\
\midrule
All E & 64.08 & 66.61 & \cellcolor{RankFirst}\textbf{91.31} & \cellcolor{RankSecond}99.37 & \cellcolor{RankSecond}96.41 & 66.90 & 89.68 & 96.20 & 80.38 \\
All S & \cellcolor{RankSecond}64.57 & 66.89 & \cellcolor{RankThird}91.21 & \cellcolor{RankFirst}\textbf{100.00} & 96.35 & \cellcolor{RankSecond}68.43 & 89.88 & 95.57 & 80.63 \\
All ES & 64.28 & 66.78 & 91.14 & \cellcolor{RankFirst}\textbf{100.00} & 96.32 & 67.85 & 89.81 & \cellcolor{RankThird}96.84 & 80.77 \\
Layer allocation & 64.19 & 66.78 & 91.20 & \cellcolor{RankSecond}99.37 & 96.35 & 67.71 & \cellcolor{RankThird}89.94 & 96.20 & 80.78 \\
\midrule
Random heads 1 & \cellcolor{RankFirst}\textbf{64.58} & \cellcolor{RankThird}67.04 & 91.04 & \cellcolor{RankSecond}99.37 & 96.33 & \cellcolor{RankSecond}68.43 & 89.90 & \cellcolor{RankThird}96.84 & 80.77 \\
Random heads 2 & 64.38 & 66.99 & 91.20 & \cellcolor{RankFirst}\textbf{100.00} & 96.32 & 67.92 & 89.85 & \cellcolor{RankSecond}97.47 & 80.64 \\
Uniform heads & \cellcolor{RankThird}64.54 & \cellcolor{RankFirst}\textbf{67.19} & 91.02 & \cellcolor{RankFirst}\textbf{100.00} & 96.33 & \cellcolor{RankFirst}\textbf{68.79} & \cellcolor{RankSecond}89.96 & \cellcolor{RankThird}96.84 & \cellcolor{RankThird}80.96 \\
\midrule
Ours & 64.30 & \cellcolor{RankSecond}67.06 & \cellcolor{RankSecond}91.28 & \cellcolor{RankFirst}\textbf{100.00} & \cellcolor{RankFirst}\textbf{96.54} & \cellcolor{RankThird}68.10 & \cellcolor{RankFirst}\textbf{90.00} & \cellcolor{RankFirst}\textbf{98.73} & \cellcolor{RankFirst}\textbf{81.24} \\
\midrule
\multicolumn{10}{c}{\textbf{Qwen adherence and causal fidelity}} \\
\midrule
\multicolumn{2}{l}{Configuration} & \multicolumn{2}{c}{\makecell[c]{Scene\\adherence}} & \multicolumn{2}{c}{\makecell[c]{Subject\\adherence}} & \multicolumn{2}{c}{\makecell[c]{Causal\\fidelity}} & \multicolumn{2}{c}{\makecell[c]{Overall}} \\
\midrule
\multicolumn{2}{l}{Full-history KV} & \multicolumn{2}{c}{63.92} & \multicolumn{2}{c}{\cellcolor{RankSecond}97.43} & \multicolumn{2}{c}{\cellcolor{RankSecond}68.02} & \multicolumn{2}{c}{\cellcolor{RankSecond}78.13} \\
\midrule
\multicolumn{2}{l}{All E} & \multicolumn{2}{c}{64.11} & \multicolumn{2}{c}{96.76} & \multicolumn{2}{c}{65.45} & \multicolumn{2}{c}{77.38} \\
\multicolumn{2}{l}{All S} & \multicolumn{2}{c}{64.75} & \multicolumn{2}{c}{\cellcolor{RankFirst}\textbf{97.70}} & \multicolumn{2}{c}{60.67} & \multicolumn{2}{c}{77.22} \\
\multicolumn{2}{l}{All ES} & \multicolumn{2}{c}{64.24} & \multicolumn{2}{c}{96.62} & \multicolumn{2}{c}{63.04} & \multicolumn{2}{c}{77.34} \\
\multicolumn{2}{l}{Layer allocation} & \multicolumn{2}{c}{63.86} & \multicolumn{2}{c}{96.08} & \multicolumn{2}{c}{63.63} & \multicolumn{2}{c}{77.24} \\
\midrule
\multicolumn{2}{l}{Random heads 1} & \multicolumn{2}{c}{\cellcolor{RankSecond}65.51} & \multicolumn{2}{c}{\cellcolor{RankThird}97.30} & \multicolumn{2}{c}{65.78} & \multicolumn{2}{c}{\cellcolor{RankThird}77.84} \\
\multicolumn{2}{l}{Random heads 2} & \multicolumn{2}{c}{\cellcolor{RankThird}65.32} & \multicolumn{2}{c}{95.14} & \multicolumn{2}{c}{61.55} & \multicolumn{2}{c}{77.18} \\
\multicolumn{2}{l}{Uniform heads} & \multicolumn{2}{c}{62.78} & \multicolumn{2}{c}{\cellcolor{RankFirst}\textbf{97.70}} & \multicolumn{2}{c}{\cellcolor{RankThird}66.26} & \multicolumn{2}{c}{77.59} \\
\midrule
\multicolumn{2}{l}{Ours} & \multicolumn{2}{c}{\cellcolor{RankFirst}\textbf{66.65}} & \multicolumn{2}{c}{97.16} & \multicolumn{2}{c}{\cellcolor{RankFirst}\textbf{68.22}} & \multicolumn{2}{c}{\cellcolor{RankFirst}\textbf{78.30}} \\
\bottomrule
\end{tabular*}
\end{table}

\clearpage
\subsection{Early references and summary readout}
\label{sec:component-ablation}

We fix the codec checkpoint and head allocation and change one aspect of memory construction or readout (Tables~\ref{tab:component-158}--\ref{tab:component-158-full}). \emph{First-frame merging} permits descriptor-based association within the first latent frame while preserving early-history protection. \emph{One-frame prefix} reduces the exact S/ES prefix from 13 latent frames to one; frames 2--13 enter summary updates, joint readout deduplicates against the shorter prefix, and exemplar protection is unchanged. \emph{No S-history readout} disables summaries at S-only heads while preserving exact context, summary updates, and E/ES readers.

\begin{table}[!ht]
\centering
\caption{Early-reference and summary-readout ablations on Navigation158. All configurations share codec weights and head allocation. Scores are 0--100; bold marks maxima.}
\label{tab:component-158}
\footnotesize
\setlength{\tabcolsep}{3pt}
\renewcommand{\arraystretch}{1.08}
\begin{tabular*}{0.88\linewidth}{@{\extracolsep{\fill}}lrrrrr@{\extracolsep{0pt}\hspace{5pt}}|@{\hspace{5pt}}rr@{}}
\toprule
Configuration & Qual. & Setting & Inter. & Cons. & Phys. & Overall & Avg.$_{16}$ \\
\midrule
First-frame merging & 81.11 & 81.18 & 81.18 & 83.81 & 63.25 & 78.11 & 81.07 \\
No S-history readout & 81.13 & 81.07 & \textbf{81.44} & \textbf{84.31} & 61.96 & 77.98 & \textbf{81.36} \\
One-frame prefix & \textbf{81.22} & 80.37 & 80.27 & 82.39 & 59.15 & 76.68 & 80.33 \\
\midrule
Ours & 81.21 & \textbf{81.90} & 80.57 & 84.10 & \textbf{63.70} & \textbf{78.30} & 81.24 \\
\bottomrule
\end{tabular*}
\end{table}

\paragraph{Early observations anchor later generation.}
Shortening the prefix weakens spatial and perspective consistency most clearly, while first-frame merging reduces geometry and subject consistency. The results support preserving both the detail and temporal coverage of early observations, consistent with Relax Forcing's persistent initial references~\cite{zhao2026relaxforcing}.

\paragraph{Summaries support continuity beyond exact context.}
Removing S-history readout improves some local metrics but reduces segment continuity, causal fidelity, and Overall. The exact prefix and recent window provide strong local references; summaries add longer-range context for progression across segments.

\begin{table}[!ht]
\centering
\caption{Individual metrics for Table~\ref{tab:component-158}, with identical case eligibility across configurations. Scores are 0--100; bold marks maxima.}
\label{tab:component-158-full}
\footnotesize
\setlength{\tabcolsep}{3pt}
\renewcommand{\arraystretch}{1.12}
\begin{tabular*}{\textwidth}{@{\extracolsep{\fill}}lcccccccc@{\extracolsep{0pt}\hspace{7pt}}|@{\hspace{7pt}}c@{}}
\toprule
\multicolumn{10}{c}{\textbf{Scene structure, viewpoint, and navigation}} \\
\midrule
\makecell[c]{Configuration} & \makecell[c]{Gated\\spatial} & \makecell[c]{Spatial} & \makecell[c]{Geometry} & \makecell[c]{Photo.\\cons.} & \makecell[c]{Persp.\\cons.} & \makecell[c]{Subject\\cons.} & \makecell[c]{NavScore} & \multicolumn{2}{c}{\makecell[c]{Visual\\plaus.}} \\
\midrule
First-frame merging & 78.71 & 78.78 & 82.03 & 78.13 & 78.39 & 86.50 & 81.18 & \multicolumn{2}{c}{58.71} \\
No S-history readout & \textbf{79.41} & \textbf{79.56} & \textbf{83.36} & 78.13 & \textbf{79.71} & 86.79 & \textbf{81.44} & \multicolumn{2}{c}{58.95} \\
One-frame prefix & 74.66 & 74.66 & 82.55 & 77.97 & 76.46 & 86.45 & 80.27 & \multicolumn{2}{c}{58.49} \\
\midrule
Ours & 77.88 & 78.06 & 83.28 & \textbf{78.45} & 79.12 & \textbf{87.30} & 80.57 & \multicolumn{2}{c}{\textbf{59.19}} \\
\midrule
\multicolumn{10}{c}{\textbf{Visual quality and temporal consistency}} \\
\midrule
\makecell[c]{Configuration} & \makecell[c]{Aesthetic} & \makecell[c]{Imaging} & \makecell[c]{Anti-\\flicker} & \makecell[c]{Dynamic\\degree} & \makecell[c]{Motion\\smooth.} & \makecell[c]{HPSv3} & \makecell[c]{Backgr.\\cons.} & \makecell[c]{Segment\\cont.} & \makecell[c]{Avg.$_{16}$} \\
\midrule
First-frame merging & 64.28 & 66.90 & 91.22 & \textbf{100.00} & 96.38 & 67.88 & 89.86 & 98.10 & 81.07 \\
No S-history readout & \textbf{64.48} & 66.73 & 91.14 & \textbf{100.00} & 96.37 & 68.08 & \textbf{90.09} & 97.47 & \textbf{81.36} \\
One-frame prefix & 64.20 & \textbf{67.15} & 91.27 & \textbf{100.00} & 96.50 & \textbf{68.21} & 89.51 & 96.84 & 80.33 \\
\midrule
Ours & 64.30 & 67.06 & \textbf{91.28} & \textbf{100.00} & \textbf{96.54} & 68.10 & 90.00 & \textbf{98.73} & 81.24 \\
\bottomrule
\end{tabular*}
\par\vspace{4pt}
\begin{tabular*}{\textwidth}{@{\extracolsep{\fill}}lcccc@{}}
\toprule
\multicolumn{5}{c}{\textbf{Qwen adherence and causal fidelity}} \\
\midrule
\makecell[c]{Configuration} & \makecell[c]{Scene\\adherence} & \makecell[c]{Subject\\adherence} & \makecell[c]{Causal\\fidelity} & \makecell[c]{Overall} \\
\midrule
First-frame merging & 66.01 & 96.35 & 67.78 & 78.11 \\
No S-history readout & 65.38 & 96.76 & 64.97 & 77.98 \\
One-frame prefix & 66.01 & 94.73 & 59.80 & 76.68 \\
\midrule
Ours & \textbf{66.65} & \textbf{97.16} & \textbf{68.22} & \textbf{78.30} \\
\bottomrule
\end{tabular*}
\end{table}

\clearpage
\subsection{Reusing a codec across memory roles}
\label{sec:codec-reuse}

S heads use summaries as their long-term branch; ES heads use them alongside exemplars. We copy either $\theta_S$ or $\theta_{ES}$ into both roles without retraining, retaining separate recurrent states and each role's original readout. Head allocation, protected context, and history budgets remain fixed.

\begin{table}[!ht]
\centering
\caption{Codec reuse on Navigation158. The S/ES columns identify the trained codec used by each role. Scores are 0--100; bold marks maxima.}
\label{tab:codec-reuse}
\footnotesize
\setlength{\tabcolsep}{3pt}
\renewcommand{\arraystretch}{1.12}
\begin{tabular*}{\linewidth}{@{\extracolsep{\fill}}lccrrrrr@{\extracolsep{0pt}\hspace{5pt}}|@{\hspace{5pt}}rr@{}}
\toprule
Configuration & S & ES & Qual. & Setting & Inter. & Cons. & Phys. & Overall & Avg.$_{16}$ \\
\midrule
Reuse $\theta_S$ & $\theta_S$ & $\theta_S$ & 81.12 & 81.12 & 80.58 & 83.69 & 62.21 & 77.74 & 80.98 \\
Reuse $\theta_{ES}$ & $\theta_{ES}$ & $\theta_{ES}$ & 81.13 & 81.17 & \textbf{81.41} & 83.51 & 62.50 & 77.94 & 80.94 \\
\midrule
Role-specific (Ours) & $\theta_S$ & $\theta_{ES}$ & \textbf{81.21} & \textbf{81.90} & 80.57 & \textbf{84.10} & \textbf{63.70} & \textbf{78.30} & \textbf{81.24} \\
\bottomrule
\end{tabular*}
\end{table}

Role-specific codecs achieve the highest Overall and lead in four dimensions (Table~\ref{tab:codec-reuse}). Reuse preserves similar visual Quality but weakens geometry, segment continuity, scene adherence, and causal fidelity (Table~\ref{tab:codec-reuse-full}). This pattern supports training summaries for their intended context: representing history without exemplars or supplementing the detail exemplars retain.

\begin{table}[!ht]
\centering
\caption{Individual metrics for the codec-reuse ablation in Table~\ref{tab:codec-reuse}. Scores are 0--100; bold marks maxima.}
\label{tab:codec-reuse-full}
\footnotesize
\setlength{\tabcolsep}{3pt}
\renewcommand{\arraystretch}{1.12}
\begin{tabular*}{\textwidth}{@{\extracolsep{\fill}}lcccccccc@{\extracolsep{0pt}\hspace{7pt}}|@{\hspace{7pt}}c@{}}
\toprule
\multicolumn{10}{c}{\textbf{Scene structure, viewpoint, and navigation}} \\
\midrule
\makecell[c]{Configuration} & \makecell[c]{Gated\\spatial} & \makecell[c]{Spatial} & \makecell[c]{Geometry} & \makecell[c]{Photo.\\cons.} & \makecell[c]{Persp.\\cons.} & \makecell[c]{Subject\\cons.} & \makecell[c]{NavScore} & \multicolumn{2}{c}{\makecell[c]{Visual\\plaus.}} \\
\midrule
Reuse $\theta_S$ & 77.81 & 77.88 & 81.88 & 78.05 & \textbf{79.61} & 86.83 & 80.58 & \multicolumn{2}{c}{58.85} \\
Reuse $\theta_{ES}$ & 77.65 & 77.67 & 82.11 & 77.96 & 78.46 & 86.81 & \textbf{81.41} & \multicolumn{2}{c}{58.78} \\
\midrule
Role-specific (Ours) & \textbf{77.88} & \textbf{78.06} & \textbf{83.28} & \textbf{78.45} & 79.12 & \textbf{87.30} & 80.57 & \multicolumn{2}{c}{\textbf{59.19}} \\
\midrule
\multicolumn{10}{c}{\textbf{Visual quality and temporal consistency}} \\
\midrule
\makecell[c]{Configuration} & \makecell[c]{Aesthetic} & \makecell[c]{Imaging} & \makecell[c]{Anti-\\flicker} & \makecell[c]{Dynamic\\degree} & \makecell[c]{Motion\\smooth.} & \makecell[c]{HPSv3} & \makecell[c]{Backgr.\\cons.} & \makecell[c]{Segment\\cont.} & \makecell[c]{Avg.$_{16}$} \\
\midrule
Reuse $\theta_S$ & \textbf{64.37} & 66.93 & 91.21 & \textbf{100.00} & 96.40 & 67.80 & 89.98 & 97.47 & 80.98 \\
Reuse $\theta_{ES}$ & 64.34 & 66.93 & 91.19 & \textbf{100.00} & 96.43 & 67.90 & 89.91 & 97.47 & 80.94 \\
\midrule
Role-specific (Ours) & 64.30 & \textbf{67.06} & \textbf{91.28} & \textbf{100.00} & \textbf{96.54} & \textbf{68.10} & \textbf{90.00} & \textbf{98.73} & \textbf{81.24} \\
\bottomrule
\end{tabular*}
\par\vspace{4pt}
\begin{tabular*}{\textwidth}{@{\extracolsep{\fill}}lcccc@{}}
\toprule
\multicolumn{5}{c}{\textbf{Scene and subject adherence, and causal fidelity}} \\
\midrule
\makecell[c]{Configuration} & \makecell[c]{Scene\\adherence} & \makecell[c]{Subject\\adherence} & \makecell[c]{Causal\\fidelity} & \makecell[c]{Overall} \\
\midrule
Reuse $\theta_S$ & 65.76 & 96.49 & 65.56 & 77.74 \\
Reuse $\theta_{ES}$ & 65.44 & 96.89 & 66.21 & 77.94 \\
\midrule
Role-specific (Ours) & \textbf{66.65} & \textbf{97.16} & \textbf{68.22} & \textbf{78.30} \\
\bottomrule
\end{tabular*}
\end{table}

\clearpage
\section{Implementation and calibration}
\label{sec:memory-details}

\subsection{Training and memory configuration}
The Exemplar Selector preserves detail in original KV entries; the Summary Codec supplies learned summaries. Their roles, training objectives, and Response-based Head Allocation follow the main method. Table~\ref{tab:configuration} collects the settings needed to reproduce the evaluated configuration.

For final adaptation, histories are generated by a frozen compressed-memory predecessor. The full-history teacher and updating student read the same observations, so supervision measures the effect of memory representation. This stage uses 30 episodes from 15 training scenes and six development episodes from four disjoint scenes.

\begingroup
\small
\setlength{\tabcolsep}{5pt}
\renewcommand{\arraystretch}{1.08}
\begin{longtable}{@{}p{.24\textwidth}p{.72\textwidth}@{}}
\caption{Configuration of the evaluated model.}\label{tab:configuration}\\
\toprule
Component & Setting \\
\midrule
\endfirsthead
\multicolumn{2}{c}{Table~\ref{tab:configuration} continued}\\
\toprule Component & Setting \\
\midrule
\endhead
\bottomrule
\endfoot
\multicolumn{2}{l}{\textbf{Backbone and training}}\\
Backbone and sampling & Frozen 14B LingBot-World v2; 40 layers, 40 heads per layer, head dimension 128. Four latent frames per chunk; four denoising steps, indices $(0,250,500,750)$, shift 5; BF16 KV. \\
Initialization & Frozen full-history teacher trajectories train standalone codecs on 300 scenes, with 7,200 local updates per codec. Exemplar-conditioned codecs start from these weights and receive 1,536 further local updates on 64 scenes.\\
Adaptation & The whole adaptation caontains 1510 updates on 150 scenes. \\
Final-stage history & Frozen compressed-memory checkpoint after continuation update 1510; Full-KV reads of the same histories supply attention and final-prediction targets. \\
Final-stage optimizer & AdamW, learning rate $3\times10^{-6}$, weight decay $0.01$, $\beta=(0.9,0.999)$, $\epsilon=10^{-8}$, gradient-norm limit 1.0. \\
Final-stage supervision & Local weight $\lambda=0.2$, averaged over layers, groups, and both roles; NMSE floor $10^{-6}$. Each local observation uses 512 fit queries and 128 evaluation queries. Whole-model loss covers all output tokens. Final training covers four noisy states and the clean pass. \\
\midrule
\multicolumn{2}{l}{\textbf{Summary and detail}}\\
Summary Codec & 256 slots per bank; state dimension 128, input dimension 256, FFN width 512; learned sigmoid update gates. Ten heads share projections; four update packets per bank. Separate codecs serve S and ES. \\
Codec parameters & 189.40M trained parameters; the final assignment uses 59.19M across 83 S and 17 ES codec groups. Counts include each active group's complete head-specific initial-slot tensor. \\
Exact context & Recent window: three latent frames. S/ES prefix: 13 latent frames, excluded from summaries. E protects first-frame tokens and representatives originating in the first 13 frames. \\
Descriptors and matching & 96 dimensions (67 key, 29 value), key/value weights $(0.70,0.30)$; pre-RoPE keys. Minimum weighted/key/value similarities: $(0.82,0.78,0.30)$; best-match margin $0.01$; dispersion limit $0.18$. \\
Exemplar selection & Budget ratio $0.25$ plus protected entries; recency/dispersion weights $(0.15,1.0)$. Full history for the first 12 latent frames; budget ramp over 60 frames. \\
\midrule
\multicolumn{2}{l}{\textbf{Head allocation}}\\
Deployed assignment & 782 E, 800 S, and 18 ES heads; fixed across cases and generation steps. \\
Calibration & Local: 15 observations from three episodes in two scenes. 
Events contains motion/return/hold for both noisy and clean pass. Whole-model: 24 observations from five episodes in three scenes. \\
Screening limits & Error ratios relative to the reference allocation: overall mean $\leq1.10$, phase mean $\leq1.18$, worst event $\leq1.35$; stored KV $\leq1.04$ times the reference. \\
\end{longtable}
\endgroup

\clearpage
\subsection{Readout and allocation details}
\label{sec:readout-details}
\label{sec:search-details}

\paragraph{Count correction.}
For bank $j$, let $z_{ji}=q^\top k_{ji}/\sqrt d$, $Z_j=\sum_i e^{z_{ji}}$, and $a_j=\sum_i e^{z_{ji}}v_{ji}/Z_j$. Representing $N_j$ entries with $M_j$ slots adds a constant logit bias $b_j=\log(N_j/M_j)$, giving
\begin{equation}
 Z_j^{\mathrm{corr}}=(N_j/M_j)Z_j,\qquad a_j^{\mathrm{corr}}=a_j.
\label{eq:count-correction}
\end{equation}
Likewise, a positive partition weight $w_A$ adds $\log w_A$ to its logits. Thus the main readout combines corrected partition masses without changing each partition's normalized output. Count correction preserves represented multiplicity in the partition prior; approximating the original query-dependent response remains the codec's learning task.

\paragraph{Codec sharing and local supervision.}
Groups of ten heads share projections while retaining head-specific initial slots and recurrent states. Input projection and decoding share an affine normalization; the feed-forward block uses a separate one. The local loss adds $0.25$ times the mean of the two largest head errors to each group's mean NMSE, emphasizing poorly approximated heads. The S codec receives local supervision; the ES codec also receives whole-model supervision.

\paragraph{Candidate screening.}
Group-level exchanges first redistribute exemplar access. The two leading whole-model candidates seed one- or two-head exchanges and E/ES changes, with trained codecs fixed. Screening compares each candidate's flow-prediction error against Full KV relative to that of the reference allocation, limiting the overall mean, phase means, worst event, and retained KV. Video evaluation selects among the candidates that pass; the deployed assignment remains fixed during generation.

\section{Efficiency measurement and storage}
\label{sec:efficiency-details}

\paragraph{Matched profiling.}
We use case 9, seed 137, and 381 frames at $832\times464$, with BF16 history resident on one exclusively reserved B200 per run. Each configuration receives one warm-up and two timed generations. Full KV and Ours use FlashAttention-2 reference attention; Ours uses the same codec checkpoint and assignment as quality evaluation.

Timing starts after model loading and includes conditioning, denoising, memory updates, checkpoint writing, VAE decoding, and cleanup; video encoding follows. NVML samples whole-device memory every 50\,ms through encoding and readback. Reported latency is the mean of two warmed runs and peak memory their maximum. Chunk latency also averages both runs; chunk-memory curves use two traces for WorldKV and Relax Forcing and one for the other methods. The longer monitoring window can make the reported whole-run peak exceed the plotted chunk peaks.

\paragraph{Storage placement.}
Quality evaluation uses lossless CPU backing for Full KV and Relax Forcing, and WorldKV retrieves eight frames from a CPU archive. Profiling places all retained history on the GPU. On the profiled sequence, WorldKV and Relax Forcing match their host-backed executions in every chunk's latent output and the final video checksum.

\paragraph{Stored KV versus attention workload.}
At head dimension 128 in BF16, a KV pair occupies 512 bytes. The final Full-KV history contains 96 latent frames with 1,508 positions per head, totaling 110.45\,GiB across 40 layers and 40 heads. Ours retains 57,345,272 pairs, or 27.34\,GiB; separate prefix or archive copies count separately. Whole-device peaks also include codec parameters, recurrent states, selector metadata, the backbone, and workspaces.

Stored entries need not all be read at once. Relax Forcing's 120-frame bank retains all 96 latent frames in this sequence, while its attention uses a subset; WorldKV retains 73.63\,GiB in its archive and local context. Their smaller read workloads explain lower latency despite larger retained-KV payloads.

\section{LLM Usage Statement}
OpenAI Codex assisted with manuscript drafting and editing, literature lookup, organizing experimental results, and code for analysis and figure preparation. We used WBench's Qwen3.8-27B beta judge to evaluate generated videos, as described in Sec.~\ref{sec:experimental-setup}. The authors take full responsibility for the final manuscript, including its technical claims, experimental results, and references.

\end{document}